\documentclass[10pt,twocolumn,letterpaper]{article}

\usepackage[pagenumbers]{cvpr}

\definecolor{tablegray}{gray}{0.40}
\newcommand{\tableformat}{\small\renewcommand{\arraystretch}{1.16}\setlength{\tabcolsep}{5pt}\setlength{\heavyrulewidth}{0.7pt}\setlength{\lightrulewidth}{0.4pt}}
\newcommand{\tablehead}[1]{\textbf{#1}}
\newcommand{\tablegroup}[1]{{\color{tablegray}\bfseries #1}}
\newcommand{\scoreci}[3]{\ensuremath{#1_{\text{\color{tablegray}\scriptsize[#2,\,#3]}}}}
\newcommand{\countpct}[2]{\ensuremath{#1_{\text{\color{tablegray}\scriptsize #2\%}}}}

\usepackage{multirow}
\usepackage{makecell}
\usepackage{array}
\usepackage{colortbl}

\usepackage{algorithm}
\usepackage[noend]{algpseudocode}

\definecolor{cvprblue}{rgb}{0.21,0.49,0.74}
\usepackage[pagebackref,breaklinks,colorlinks,allcolors=cvprblue]{hyperref}

\AtEndPreamble{%
  \crefname{appendix}{Supp.~Sec.}{Supp.~Secs.}
  \Crefname{appendix}{Supplementary Section}{Supplementary Sections}
  \crefname{subappendix}{Supp.~Sec.}{Supp.~Secs.}
  \Crefname{subappendix}{Supplementary Section}{Supplementary Sections}
}

\def\confName{CVPR}
\def\confYear{2027}

\title{AuditMap: Self-Auditing Spatial Video Agents with Persistent Map}

\author{Weixing Wang$^{1,5}$\quad
Joya Chen$^{2}$\quad
Zifeng Ding$^{3}$\quad
Christoph Meinel$^{4}$\quad
Kevin Qinghong Lin$^{6}$\\[0.4em]
{\normalsize
$^{1}$Hasso Plattner Institute\quad
$^{2}$National University of Singapore\quad
$^{3}$University of Cambridge}\\
{\normalsize
$^{4}$German University of Digital Science\quad
$^{5}$University of Potsdam\quad
$^{6}$University of Oxford}}

\begin{document}
\maketitle

\begin{abstract}
Vision-Language Model agents can query geometric tools, yet a plausible tool response may describe the wrong object when the agent supplies an incorrect input. Reusing such a measurement can propagate the error through subsequent reasoning and memory. To address this problem, we introduce \textbf{AuditMap}, an auditing method that checks 3D measurement tool arguments against grounding visual input, requests re-observation after failed checks, and retains the resulting evidence in a persistent  map. When later evidence resolves an earlier failure, AuditMap can replace that tool response and regenerate the continuation while retaining acquired observations. We evaluate AuditMap with five backbones on two spatial benchmarks. Qwen3.8-27B reaches 68.1\% on VSI-Bench-Debiased, 14.4 percentage points above direct answering. Successful teacher rollouts also provide supervised tool-use trajectories: after one training epoch, Qwen3.5-9B with AuditMap reaches 62.7\%, compared with 48.1\% for pretrained direct answering on the same questions. Code is available at \url{https://github.com/weixingW/AuditMap}
\end{abstract}

\suppressfloats[t]
\begin{figure}[t]
    \centering
    \includegraphics[width=\columnwidth]{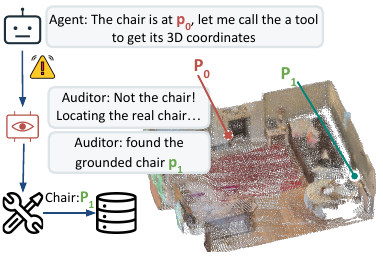}
    \caption{\textbf{AuditMap: VLM agent self-auditing.}
    The agent audits a tool measurement before use.
    Accepted measurements update persistent map.}
    \label{fig:teaser}
\end{figure}

\section{Introduction}
\label{sec:intro}

Vision-Language Models (VLMs) have made substantial progress in recognizing objects and reasoning about spatial relations in videos~\cite{vsi,spatialvlm,spatialrgpt,spatialllm,cambrians}.
Agents extend these abilities by querying geometric measurements and reconstructed scene views via tool-using~\cite{vadar,spatialclaw,skill3d,despatial}.
These queries let an agent combine visual observations with measured positions, distances, and directions while answering a question.
As observations accumulate, structured memories organize the associated objects and measurements across frames, reducing the need to keep every image in active context~\cite{mindpalace,allospatial,reasmory}.

Yet it is non-trival to store and refer these spatial measurement effectively.
For example, an agent trying to locate the 3D coordinates of a chair may accidentally provide the 2D-to-3D conversion tool with the position of the fireplace, obtaining a wrong 3D position as shown in~\cref{fig:teaser}. This position error can mislead subsequent distance or direction calculations, leading to task failure. Correcting the error requires attributing it to the wrong 3D measurement, which comes from auxiliary tool results and thus remains challenging to the agent.
Our preliminary diagnosis in \cref{sec:preliminary_analysis} finds frequent off-target object positions in tool inputs and shows that replacing them with ground-truth positions can recover answers from recorded rollouts.

To address the problem of unverified tool results entering reasoning traces, we introduce an Auditable Spatial Video Agent, \textbf{AuditMap} with three connected components. \textbf{(i) Measurement auditing and re-observation.} When the agent requests a spatial measurement, an auditor separately localizes the named object in the requested frame. The measurement is returned only if the click lies in the predicted region and has sufficient reconstruction confidence. This checks whether the position corresponds to the intended object before it enters the reasoning. Failed checks prompt re-observation; targets unresolved after limited retries receive no position. \textbf{(ii) Persistent map.} A memory bank retains observed frames, accepted measurements, and unresolved targets on a timeline. Keeping measurements with their observing frames enables re-inspection after images leave active context.
A summary with a fixed size limit controls context growth, while full records remain retrievable.
\textbf{(iii) Trace correction.} When later observations resolve an earlier failure, AuditMap replaces the failed tool response and regenerates subsequent reasoning within the remaining budget.
This removes the earlier continuation so calculations can use the corrected measurement.
The preserved map supplies previously collected evidence during regeneration.
\Cref{fig:teaser} illustrates measurement checking and memory updates.

To validate the effectiveness of AuditMap, we compare with top-performing spatial video understanding baselines on two challenging benchmarks VSI-Bench-Debiased~\cite{debiased} and MindCube-Tiny~\cite{mindcube}. AuditMap increases Qwen3.8-27B by 14.4 percentage points over the 64-frame direct answering, even surpassing Claude Opus 5 by 6 points. Moreover, our constructed memory demonstrate reusability across across questions derived from the same video, reducing measurement-tool calls by approximately 20\% in two sets of training scenes. AuditMap could also serve as data enginee, offer supervision for lightweight VLMs. After a round of supervised fine-tuning (SFT) with successful Qwen3.8-27B AuditMap rollouts, Qwen3.5-9B has a 7.5 percentage point gain compared to variant trained with 64-frame direct answer baseline. Our contributions are:
\begin{itemize}
    \setlength{\itemsep}{0pt}
    \item We introduce AuditMap, an auditable video agent enabling measurement auditing, re-observation, and trace correction with a persistent map. It also demonstrates great resuability across questions from the same video.
    \item  We build a spatial tool harness and evaluate AuditMap with five backbones on two benchmarks. Extensive experiments verify the advantage of AuditMap over strong baselines.
    \item AuditMap also serves as great data enginee, we show that a small Qwen3.5-9B trained on successful AuditMap rollouts can even outperform GPT-5.6-luna.
\end{itemize}

\section{Related Work}
\label{sec:related}
\paragraph{Spatial Video Understanding with tool-use.}
Thinking in Space and MindCube examine how models recover spatial relations from videos and limited views~\cite{vsi,mindcube}.
Spatial recontruction and 3D-informed model designs improve these abilities~\cite{spatialvlm,spatialrgpt,spatialllm,cambrians}, while tool interfaces provide additional visual and geometric evidence during reasoning.
For multi-step spatial analysis, SpatialClaw maintains a stateful Python environment, and Think3D lets agents inspect new views of a reconstructed scene~\cite{spatialclaw,think3d}.
DeSpatial further consolidates object geometry across views, while Skill-3D develops reusable scene-specific tool-use procedures~\cite{despatial,skill3d}.
Faithful geometry alone, however, does not ensure that an agent's tool input selects the intended object.
AuditMap complements these interfaces by checking requested positions against the named object and prompting re-observation after a failed check.

\paragraph{Agent’s Verification and Correction.}
Agent tool responses need to be verificable and correctable. CRITIC turns tool feedback into critiques and response revisions~\cite{react,critic}. Self-Refine iterates generation and self-critique, while Reflexion retains reflections for subsequent trials~\cite{selfrefine,reflexion}. Because revision depends on the feedback signal, simply reconsidering an answer does not reliably correct reasoning errors~\cite{selfcorrect,selfcorrectsurvey}. Chain-of-Verification reduces the influence of the draft by answering verification questions separately~\cite{cove}. Spatial measurements require a specific check instead: whether the queried location belongs to the named object and has usable geometry. AuditMap performs this check before releasing a measurement; when later observations resolve a failed request, it replaces that tool response and regenerates the subsequent reasoning.

\paragraph{Scene Memory.}
Scene memories keep earlier observations retrievable as the conversation grows, using event histories, object records, and informative scene snapshots~\cite{videoagentmem,mem3d,remembr}.
Organizing these observations into object and environment graphs further supports spatial and temporal reasoning~\cite{conceptgraphs,mindpalace}.
For reconstructed scenes, AlloSpatial checks geometric and semantic consistency while building spatial representations, and Reasmory validates programs before executing them over 3D memory~\cite{allospatial,reasmory}.
Beyond retrieval, LedgerMind constrains claims to active evidence records, and PACMI updates dependent memories when earlier evidence changes~\cite{ledgermind,pacmi}.
Revising an earlier tool response additionally requires retaining observations collected after that step.
AuditMap preserves observing frames, accepted positions, and unresolved targets in a persistent map based on a time line, so regenerated reasoning can reuse collected evidence while a fixed-size summary limits active context.

\section{Spatial Measurements need Evidences}
\label{sec:diagnosis}
\subsection{Problem Definitions}
\begin{figure*}[t]
    \centering
    \begin{subfigure}[t]{0.32\textwidth}
        \centering
        \includegraphics[width=\linewidth]{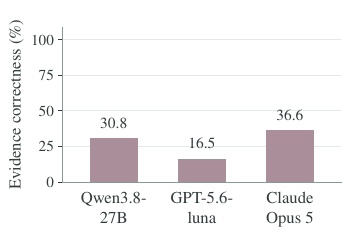}
        \caption{All-correct evidence rate.}
        \label{fig:diagnosis_frequency}
    \end{subfigure}\hfill
    \begin{subfigure}[t]{0.32\textwidth}
        \centering
        \includegraphics[width=\linewidth]{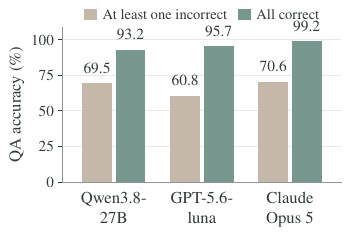}
        \caption{Relationship between evidence correctness and QA accuracy.}
        \label{fig:diagnosis_grounding}
    \end{subfigure}\hfill
    \begin{subfigure}[t]{0.32\textwidth}
        \centering
        \includegraphics[width=\linewidth]{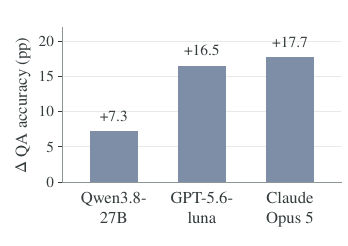}
        \caption{$\Delta$ QA gains by correcting evidence.}
        \label{fig:diagnosis_gt_repair}
    \end{subfigure}
    \caption{Evidence correctness, its relationship with QA accuracy, and paired QA gains after correcting recorded positions with GT box centers. Evidence is all correct when all three tool inputs lie within their named objects' GT boxes, expanded by 0.5\,m. Grounding uses 237, 284, and 322 fully checkable traces for Qwen, GPT, and Opus, respectively, from 336 questions per model. }
    \label{fig:diagnosis}
\end{figure*}
Given a video $\mathcal{V}$ and a question $\mathcal{Q}$, a tool-using VLM $\phi(\cdot)$ alternates between reasoning, tool requests, and responses before answering.
Let $\tau_k$ denote the trace through interaction $k$, whose tool request is $a_k$.
A point query $(o,t,\mathbf p)$ names an object $o$ and a normalized pixel $\mathbf p\in[0,1]^2$ in frame $I_t$ at timestamp $t$.
The geometry tool retrieves the reconstructed 3D position at that pixel.
It can therefore execute correctly even when the agent clicks another object, while reconstruction error can corrupt a correctly visual evidence found by the agent.

The agent may then use the wrong 3D position to calculate a distance or direction later in the rollout. That result remains in the trace even if a corrected position is added later.
Using ground-truth (GT) annotations, we test whether replacing recorded positions and updating the calculations that used them improves the final answer.
At inference, AuditMap must instead check measurements and obtain corrective evidence from observed frames and reconstructed geometry, without GT positions or reference answers.

\subsection{Probe Experiments of Spatial Evidence}
\label{sec:preliminary_analysis}
Two experiments examine tool-input grounding and the effect of correcting measurements, followed by a test of detection and re-observation.
We run Qwen3.8-27B, GPT-5.6-luna, and Claude Opus 5 with shared spatial tools and no auditing on 336 relative-direction questions from ARKitScenes videos~\cite{arkitscenes} in VSI-Bench.
For example, consider whether a chair is left or right when standing by a table and facing a sofa.
The agent queries selected pixels in video frames to obtain 3D positions for these three objects.
The viewpoint tool places the observer at the table's position, faces toward the sofa's position, and computes the chair's relative direction for the agent's answer.

\textbf{Is frontier VLMs bad at evidence tracking?}
We inspect these three inputs after the rollout.
For diagnosis only, we align reconstructed and annotated scene coordinates, then compare each position with GT boxes of its named category, expanded by 0.5\,m.
A position is \emph{off target} if it lies outside every such box.
We include only traces with all three positions checkable and they are split by whether all three positions are correct.
This criterion can reflect localization or reconstruction error.
\Cref{fig:diagnosis_frequency} shows that even for Claude Opus 5, only 36.6\% of the traces successfully find all evidences. And as shown in \Cref{fig:diagnosis_grounding}, accuracy drops significantly up to 30 percentage points when there is incorrect evidence in the trace.
We next test if we can recover the accuracy by editing the evidence.

\textbf{How evidence impacts task accuracy}
We select questions with one annotated instance of each queried category and an editable viewpoint call, so the object to correct is unambiguous.
For each question, we form two versions of the same recorded trace.
One is unchanged; in the other, we replace incorrect positions with GT box centers in the reconstruction's coordinate system, update those positions wherever they appear, and recompute the viewpoint reply.
We request a new final answer from each version, with further tool use disabled and the reference answer withheld.
This gives 165 pairs for Qwen, 242 for GPT, and 209 for Opus.
\Cref{fig:diagnosis_gt_repair} shows gains of 7.3--17.7 percentage points with the corrected trace.
These gains show that revising recorded positions and their subsequent uses can recover answers without new frames or a different reconstruction. This motivates correcting affected reasoning once new observations supply a reliable measurement.

\textbf{Evidence is expensive in practice.}
At inference, measurement checks must rely on the observed images and reconstructed geometry because we do not have ground truth. In the next experiment, we probe a separate frozen Qwen3.8-27B to predict boxes and checks click containment based on the object name and the chosen frame and compare with GT. In total it rejects 90.5\% of incorrect evidence. Re-observation is therefore needed to recover valid targets rejected by the initial check. In the case where clicks are rejected because the object was not in the frame,
we repair it by searching in the nearby 8 frames: first provide a grid view and zoom in on a selected full-frame, followed by re-probing.
For the 241 incorrect evidence, full-frame localization produces a point in 47.3\% of attempts; 81.6\% of these points are on target.
These results support selecting a useful view before precise localization and retaining unresolved targets for later search.
\Cref{sec:diagnosis_appendix} gives the full registration procedure and diagnostic outcomes.

\section{AuditMap}
\label{sec:method}

\begin{figure*}[t]
    \centering
    \includegraphics[width=\textwidth]{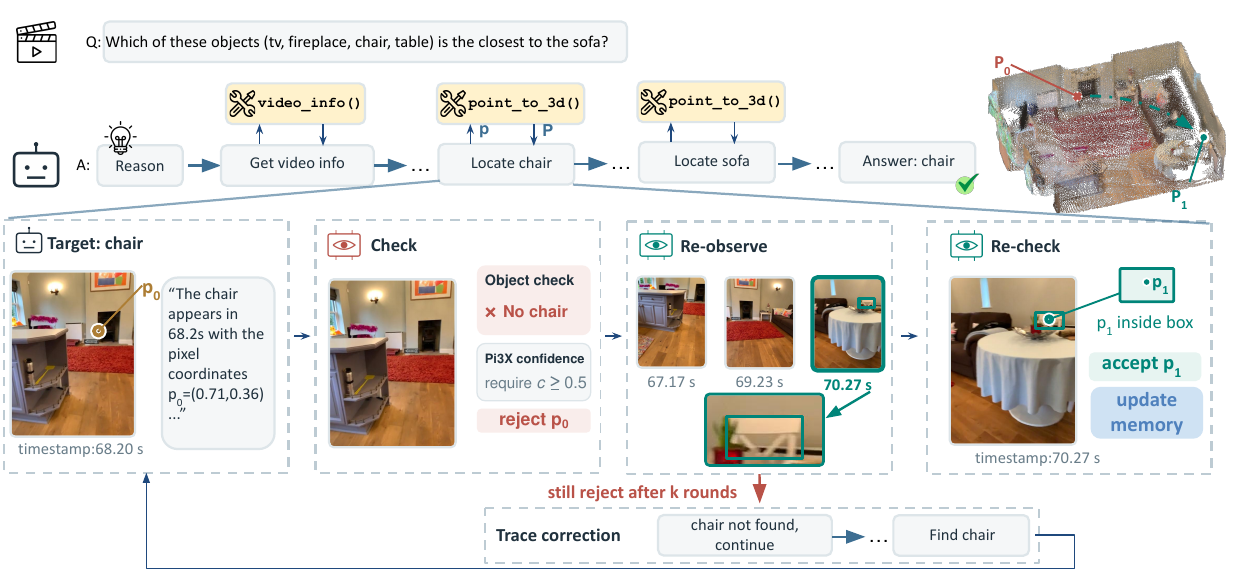}
    \caption{Illustrative AuditMap rollout. The agent requests the chair's 3D position but clicks the fireplace at $p_0$. The auditor cannot localize the chair in this frame, so it withholds the measurement and requests re-observation. A new click $p_1$ passes localization and reconstruction-confidence checks, returning a position that updates the persistent map. If re-observation fails, the agent continues with the chair unresolved; a later accepted position can replace the failed response and regenerate subsequent reasoning while retaining the current map.}
    \label{fig:method}
\end{figure*}
\textbf{Overviews.}
We propose AuditMap to address the evidence correction problem. AuditMap adds three components to the agent's execution harness:
an \textbf{(i) auditor} sits between the agent and its tools, checking requested positions before returning measurements and guiding re-observation when checks fail,
a \textbf{(ii) persistent map} retains observations and accepted measurements. and a \textbf{trace correction mechanism} that replaces a previous step results and regenerates subsequent reasoning using the persistent map.
\Cref{fig:method} illustrates overall pipeline of auditing and trace correction.

\paragraph{Available spatial tools.}
We use Pi3X~\cite{pi3} to reconstruct each video once and cache 3D points, camera poses, and reconstruction confidence. Using those reconstruction information, we build
17 spatial tools cover video information and frame access, 3D measurements and geometric views, persistent map, and audit status and answer submission.
The agent uses these tools to obtain observations and positions; the auditor checks requests for object positions before returning them.
\Cref{sec:tool_interface} lists the full tools and implementation packages.

\subsection{Measurement Auditing and Re-observation}
\paragraph{Checking a requested position.}
For the point query $(o,t,\mathbf p)$ introduced in \cref{sec:diagnosis}, the auditor localizes object $o$ in frame $I_t$ with a separate call to the agent's VLM.
This call receives only the object name and source frame, withholding the proposed click and the agent's reasoning.
It returns boxes for visible instances or reports that the object is not visible.
Let $\hat{\mathcal B}_o^{+}$ be the union of these boxes after expanding each side by 0.02 in normalized image coordinates.
Let $c(t,\mathbf p)\in[0,1]$ denote Pi3X's reconstruction confidence at the clicked pixel in the reconstructed frame nearest $t$.
The box check tests object localization, while $c$ expresses confidence in the reconstructed geometry at that pixel.
We return the measurement only when both checks pass:
\begin{equation}
    \alpha(o,t,\mathbf p)=\mathbf 1\bigl[\mathbf p\in\hat{\mathcal B}_o^{+}\bigr] \,\mathbf 1\bigl[c(t,\mathbf p)\ge 0.5\bigr].
    \label{eq:accept}
\end{equation}
Accepted positions are returned to the agent and recorded in memory.
For a failed check, the auditor withholds the position and returns an annotated frame with the click, predicted boxes, and failure reason.
This feedback guides the next observation.
Without a reconstruction, the 2D version of the query uses only box containment.

\paragraph{Obtaining a better observation.}
If the object is localized but the initial agent click falls outside its boxes, the agent re-clicks the marked frame.
For low reconstruction confidence, the auditor searches within a predicted box for a point meeting the confidence threshold and returns its position when available.
If the object is not found, the auditor searches neighboring keyframes, first within 3 seconds and then between 3 and 6 seconds from the failed view.
The auditor selects a view from a grid of up to eight frames and localizes the object again in that full frame, following the two-stage procedure examined in \cref{sec:preliminary_analysis}.
The agent receives the frame, timestamp, and box; a subsequent click undergoes the same checks. After two unsuccessful agent re-clicks, any prior accepted position remains available; otherwise the object is marked unresolved without a position, and the agent continues using other observations. Apart from visual evidence audit, we also introduce a final distance check because correct object locations alone do not specify distances between object surfaces.
For distance-related questions with accepted observations and usable points for both objects, the auditor estimates surface distance from filtered reconstructed points within their localized boxes and reports it to the agent.
A submitted distance more than 30\% from this estimate triggers one answer revision. \Cref{sec:audit_implementation} gives the detailed filtering and distance calculation.

\subsection{Persistent  Map}
\begin{figure}[t]
    \centering
    \includegraphics[width=\columnwidth]{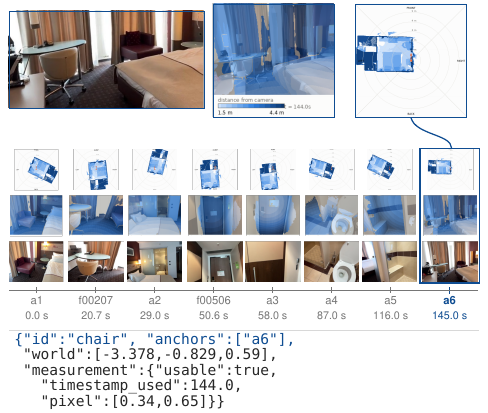}
    \caption{Illustration of the persistent map interface. Frames form a timestamped timeline, with geometric views above and object records below.}
    \label{fig:cognitive_map}
\end{figure}
Re-observation adds frames and measurements that the agent may need to revisit as the rollout continues. AuditMap preserves this evidence outside the conversation in a persistent map $\mathcal M_k$ after interaction $k$. For each object, the map links accepted positions to their observing frames and timestamps; unresolved objects are retained without an assigned position.
Its timeline of frames and geometric views lets the agent locate these observations for re-inspection, as shown in \cref{fig:cognitive_map}. As this record grows, the harness limits its contribution to active context by supplying a text summary with a fixed size limit and removing earlier images. But the agent can still retrieve the complete records and original images when it needs to re-inspect an observation.

Since the persistent map only stores scene evidence and object information, it allows reuse across questions about the same video. An answer to a new question can thus inherit general scene records by initializing its map with the previous one.

\subsection{Trace Correction}
\paragraph{Resolving an earlier failure.}
An object marked unresolved in the map may become visible in a later retrieved frame.
The auditor therefore checks unresolved objects named in the question as new frames arrive, with up to six localization calls per object.
If it finds an in-box point with usable geometry, it accepts that position without another agent click; a later accepted click can resolve the object in the same way.

Suppose the object became unresolved at interaction $A$ and its position is accepted at $B>A$.
By $B$, the agent may have drawn conclusions from the incomplete evidence available after $A$.
Appending the accepted position would retain these conclusions, so AuditMap replaces the failed response at $A$ with the accepted measurement and its later observation time, removes subsequent messages, and regenerates the continuation:
\begin{equation}
    (\tau_B,\mathcal M_B)
    \longmapsto
    (\tau_{A-1}\oplus(a_A,\widehat r_A),\mathcal M_B).
    \label{eq:restart}
\end{equation}
Here, $\oplus$ concatenates trace messages, and $\widehat r_A$ is the corrected response.
The retained map $\mathcal M_B$ supplies observations acquired after $A$ to the regenerated reasoning, so correcting the trace does not require repeating the search.

\paragraph{Keeping correction bounded.}
To leave resources for regenerated reasoning, AuditMap permits at most one restart, only while tool calls, elapsed time, and cumulative agent tokens are each below 75\% of their caps.
The failed response must also remain in active history for replacement.
If a restart is allowed, it retains resource counters so regeneration uses only the remaining budget; otherwise, the accepted position remains usable in the ongoing trace.
If the object is never resolved, no position is assigned and any final answer uses the remaining evidence.
\Cref{alg:auditmap} combines these steps into the complete rollout.

\begin{algorithm}[t]
\caption{AuditMap rollout.}
\label{alg:auditmap}
\footnotesize
\begin{algorithmic}[1]
\State $\mathcal M\gets\mathrm{Overview}$; $U\gets\emptyset$
\While{budget remains and no accepted answer}
    \State $a_k\gets\mathrm{Agent}(\tau_{k-1},\mathrm{Summary}(\mathcal M))$
    \If{point query $(o,t,\mathbf p)$}
        \For{$j=0,1,2$}
            \If{$j>0$}
                \State $(t,\mathbf p)\gets\mathrm{Reobserve}(o,t,\mathbf p)$
            \EndIf
            \State $(r_k,\alpha)\gets\mathrm{Audit}(o,t,\mathbf p)$
            \If{$\alpha=1$}
                \State update $\mathcal M$ with $r_k$; \textbf{break}
            \EndIf
        \EndFor
        \If{$\alpha=0$}
            \State withhold position; mark $o$ unresolved
            \State $U\gets U\cup\{(o,k)\}$ \Comment{question objects only}
        \EndIf
    \ElsIf{retrieved frame $I_t$}
        \State audit $I_t$ for $U$; update $\mathcal M$
    \ElsIf{absolute-distance answer}
        \State absolute-distance check \Comment{one revision}
    \EndIf
    \If{newly accepted $o$ with $(o,A)\in U$}
        \State restart by \cref{eq:restart} if unused and below 75\% of caps
        \State $U\gets U\setminus\{(o,A)\}$ \Comment{retain $\mathcal M$}
    \EndIf
\EndWhile
\State keep $U$ unresolved \Comment{no position; no restart}
\State use remaining evidence for any answer
\end{algorithmic}
\end{algorithm}

\section{Experiments}
\label{sec:experiments}

\subsection{Experimental Setup}
\textbf{Benchmarks and metrics.}
We use VSI-Bench-Debiased and MindCube-Tiny as primary benchmarks.
Compared with the original VSI-Bench, VSI-Bench-Debiased filters questions that are predictable from non-visual statistical cues, making the evaluation more dependent on visual spatial understanding~\cite{debiased}.
VSI-Bench-Debiased contains 2,362 questions across eight spatial tasks; numerical questions use mean relative accuracy (MRA), and multiple-choice questions use accuracy.
Its overall score averages the eight task means, first averaging the three relative-direction difficulty levels.
MindCube-Tiny contains 1,050 questions from 2--4 views: Rotation (200), Among (600), and Around (250).
We report category accuracies and the overall question-averaged accuracy. Additional evaluations on full VSI-Bench (5,130 questions)~\cite{vsi} and ReVSI-Tiny (1,093 questions, all-frame annotations)~\cite{revsi} appear in \cref{sec:experiment_details}.

\textbf{Backbones and methods.}
We compare five backbones with fixed decoding configurations: Qwen3.8-27B~\cite{qwen38_27b}, Qwen3.5-9B~\cite{qwen35_9b}, thinking-enabled Gemma-4-31B~\cite{gemma4}, GPT-5.6-luna~\cite{gpt56luna}, and Claude Opus 5~\cite{opus5}.
Qwen3.8 uses thinking; GPT-5.6-luna uses medium reasoning effort, and Opus uses summarized thinking.
AuditMap uses the same checkpoint for agent reasoning and the auditor's separate VLM calls.
We additionally evaluate a SFT Qwen3.5-9B checkpoint in a separate row.
The four baselines are:
\begin{itemize}
    \setlength{\itemsep}{0pt}
    \item \textbf{Direct:} One chain-of-thought request receives 64 uniformly sampled video frames, or all 2--4 MindCube views, and returns an answer without tools.
    \item \textbf{Tool Agent:} A tool-using baseline with auditing persistent map disabled disabled.
    \item \textbf{Think3D}~\cite{think3d}: The agent reconstructs 32 frames with Pi3 and renders new viewpoints for up to three rounds.
    \item \textbf{AlloSpatial}~\cite{allospatial}: The agent receives 32 sampled frames plus the final frame and queries its DA3-Giant and SAM3 perception tools to construct spatial representations.
\end{itemize}

\textbf{Evaluation protocol.}
We rerun Think3D and AlloSpatial with each backbone, using the same question annotations, model service, and benchmark scorer as our methods.
Their decoding settings follow their implementations: temperature 1.0 for Think3D and 0 for AlloSpatial; our methods retain each backbone's frozen settings.
MindCube gives 2--4 still photos per question rather than a video.
To run on such inputs, we make a small modification to the harness: the views are treated as ordered frames, the bird's-eye map marks each view's camera position and facing, and two tools report the camera motion between two views and which view looks toward the viewer's left, right, or back.
Tool Agent and AuditMap use the same modified tools; VSI-Bench-Debiased runs without this modification.

The rollout caps prevent unbounded execution; the methods are not matched for total inference cost or reconstruction inputs. Transport failures are recorded separately from completed responses without answers.
All reported spatial scores use native predictions without post-hoc numerical calibration. \Cref{sec:experiment_details} gives implementation settings, tool interfaces, and answer extraction.

\begin{table*}[!t]
\centering
\definecolor{gain}{HTML}{67AE6E}
\definecolor{loss}{HTML}{B34A44}
\definecolor{oursbg}{HTML}{EDF4FC}
\caption{\textbf{VSI-Bench-Debiased comparisons.} Raw numerical MRA and choice accuracy (\%). Avg. equally weights eight tasks, averaging relative-direction levels first. Bold marks the best completed frozen-model point estimate within each backbone. Subscripts give AuditMap minus each baseline in percentage points. }
\label{tab:benchmark}
\resizebox{\textwidth}{!}{%
\scriptsize
\setlength{\tabcolsep}{2pt}
\renewcommand{\arraystretch}{1.10}
\begin{tabular}{@{}>{\raggedright\arraybackslash}p{8.4em}*{9}{>{\centering\arraybackslash}p{4.6em}}@{}}
\toprule
\multirow{2}{*}{\tablehead{Method}} & \multicolumn{4}{c}{\tablehead{Numerical (MRA, \%)}} & \multicolumn{4}{c}{\tablehead{Multiple Choice (Acc., \%)}} & \multirow{2}{*}{\tablehead{Avg.}} \\
\cmidrule(lr){2-5}\cmidrule(lr){6-9}
 & \tablehead{Count} & \tablehead{Abs.D} & \tablehead{Obj.S} & \tablehead{Room} & \tablehead{Rel.Dir} & \tablehead{Rel.D} & \tablehead{Order} & \tablehead{Route} &  \\
\midrule
\multicolumn{10}{@{}l}{\tablegroup{Qwen3.8-27B}} \\
Direct & \ensuremath{52.2_{\text{\tiny \textcolor{gain}{(+4.2)}}}} & \ensuremath{35.8_{\text{\tiny \textcolor{gain}{(+24.8)}}}} & \ensuremath{57.0_{\text{\tiny \textcolor{gain}{(+5.1)}}}} & \ensuremath{48.5_{\text{\tiny \textcolor{gain}{(+22.4)}}}} & \ensuremath{66.8_{\text{\tiny \textcolor{gain}{(+19.0)}}}} & \ensuremath{65.8_{\text{\tiny \textcolor{loss}{(-1.3)}}}} & \ensuremath{72.3_{\text{\tiny \textcolor{gain}{(+5.7)}}}} & \ensuremath{31.6_{\text{\tiny \textcolor{gain}{(+35.1)}}}} & \ensuremath{53.7_{\text{\tiny \textcolor{gain}{(+14.4)}}}} \\
Tool Agent & \ensuremath{47.7_{\text{\tiny \textcolor{gain}{(+8.6)}}}} & \ensuremath{44.5_{\text{\tiny \textcolor{gain}{(+16.0)}}}} & \ensuremath{56.2_{\text{\tiny \textcolor{gain}{(+5.8)}}}} & \ensuremath{69.9_{\text{\tiny \textcolor{gain}{(+1.0)}}}} & \ensuremath{74.0_{\text{\tiny \textcolor{gain}{(+11.9)}}}} & \ensuremath{58.1_{\text{\tiny \textcolor{gain}{(+6.5)}}}} & \ensuremath{73.9_{\text{\tiny \textcolor{gain}{(+4.1)}}}} & \ensuremath{62.3_{\text{\tiny \textcolor{gain}{(+4.4)}}}} & \ensuremath{60.8_{\text{\tiny \textcolor{gain}{(+7.3)}}}} \\
Think3D & \ensuremath{52.8_{\text{\tiny \textcolor{gain}{(+3.5)}}}} & \ensuremath{40.7_{\text{\tiny \textcolor{gain}{(+19.9)}}}} & \ensuremath{58.4_{\text{\tiny \textcolor{gain}{(+3.6)}}}} & \ensuremath{52.8_{\text{\tiny \textcolor{gain}{(+18.1)}}}} & \ensuremath{62.7_{\text{\tiny \textcolor{gain}{(+23.1)}}}} & \ensuremath{\textbf{67.4}_{\text{\tiny \textcolor{loss}{(-2.9)}}}} & \ensuremath{73.6_{\text{\tiny \textcolor{gain}{(+4.4)}}}} & \ensuremath{61.4_{\text{\tiny \textcolor{gain}{(+5.3)}}}} & \ensuremath{58.7_{\text{\tiny \textcolor{gain}{(+9.4)}}}} \\
AlloSpatial & \ensuremath{48.3_{\text{\tiny \textcolor{gain}{(+8.0)}}}} & \ensuremath{51.2_{\text{\tiny \textcolor{gain}{(+9.4)}}}} & \ensuremath{54.4_{\text{\tiny \textcolor{gain}{(+7.6)}}}} & \ensuremath{64.4_{\text{\tiny \textcolor{gain}{(+6.5)}}}} & \ensuremath{64.1_{\text{\tiny \textcolor{gain}{(+21.8)}}}} & \ensuremath{66.8_{\text{\tiny \textcolor{loss}{(-2.3)}}}} & \ensuremath{63.5_{\text{\tiny \textcolor{gain}{(+14.5)}}}} & \ensuremath{50.0_{\text{\tiny \textcolor{gain}{(+16.7)}}}} & \ensuremath{57.8_{\text{\tiny \textcolor{gain}{(+10.3)}}}} \\
\cellcolor{oursbg}\textbf{AuditMap} & \cellcolor{oursbg}\textbf{56.3} & \cellcolor{oursbg}\textbf{60.6} & \cellcolor{oursbg}\textbf{62.1} & \cellcolor{oursbg}\textbf{70.9} & \cellcolor{oursbg}\textbf{85.9} & \cellcolor{oursbg}64.5 & \cellcolor{oursbg}\textbf{78.0} & \cellcolor{oursbg}\textbf{66.7} & \cellcolor{oursbg}\textbf{68.1} \\
\midrule
\multicolumn{10}{@{}l}{\tablegroup{Qwen3.5-9B}} \\
Direct & 40.4 & 30.3 & 55.7 & 49.7 & 48.0 & 61.6 & 60.4 & 38.6 & 48.1 \\
Tool Agent & \ensuremath{37.5_{\text{\tiny \textcolor{loss}{(-3.6)}}}} & \ensuremath{28.7_{\text{\tiny \textcolor{gain}{(+18.7)}}}} & \ensuremath{37.6_{\text{\tiny \textcolor{loss}{(-3.2)}}}} & \ensuremath{69.3_{\text{\tiny \textcolor{gain}{(+0.3)}}}} & \ensuremath{39.6_{\text{\tiny \textcolor{gain}{(+21.6)}}}} & \ensuremath{35.5_{\text{\tiny \textcolor{gain}{(+7.1)}}}} & \ensuremath{53.8_{\text{\tiny \textcolor{gain}{(+6.0)}}}} & \ensuremath{32.5_{\text{\tiny \textcolor{loss}{(-9.6)}}}} & \ensuremath{41.8_{\text{\tiny \textcolor{gain}{(+4.6)}}}} \\
Think3D & \ensuremath{\textbf{41.6}_{\text{\tiny \textcolor{loss}{(-7.7)}}}} & \ensuremath{32.0_{\text{\tiny \textcolor{gain}{(+15.4)}}}} & \ensuremath{\textbf{51.9}_{\text{\tiny \textcolor{loss}{(-17.5)}}}} & \ensuremath{46.4_{\text{\tiny \textcolor{gain}{(+23.2)}}}} & \ensuremath{41.7_{\text{\tiny \textcolor{gain}{(+19.5)}}}} & \ensuremath{\textbf{60.6}_{\text{\tiny \textcolor{loss}{(-18.1)}}}} & \ensuremath{\textbf{67.9}_{\text{\tiny \textcolor{loss}{(-8.2)}}}} & \ensuremath{\textbf{43.9}_{\text{\tiny \textcolor{loss}{(-21.1)}}}} & \ensuremath{\textbf{48.2}_{\text{\tiny \textcolor{loss}{(-1.8)}}}} \\
AlloSpatial & \ensuremath{2.5_{\text{\tiny \textcolor{gain}{(+31.4)}}}} & \ensuremath{3.3_{\text{\tiny \textcolor{gain}{(+44.1)}}}} & \ensuremath{3.9_{\text{\tiny \textcolor{gain}{(+30.5)}}}} & \ensuremath{2.4_{\text{\tiny \textcolor{gain}{(+67.2)}}}} & \ensuremath{14.8_{\text{\tiny \textcolor{gain}{(+46.4)}}}} & \ensuremath{24.5_{\text{\tiny \textcolor{gain}{(+18.1)}}}} & \ensuremath{25.5_{\text{\tiny \textcolor{gain}{(+34.3)}}}} & \ensuremath{9.6_{\text{\tiny \textcolor{gain}{(+13.2)}}}} & \ensuremath{10.8_{\text{\tiny \textcolor{gain}{(+35.6)}}}} \\
\cellcolor{oursbg}\textbf{AuditMap} & \cellcolor{oursbg}33.9 & \cellcolor{oursbg}\textbf{47.4} & \cellcolor{oursbg}34.4 & \cellcolor{oursbg}\textbf{69.6} & \cellcolor{oursbg}\textbf{61.2} & \cellcolor{oursbg}42.6 & \cellcolor{oursbg}59.7 & \cellcolor{oursbg}22.8 & \cellcolor{oursbg}46.4 \\
\addlinespace[1pt]
\multicolumn{10}{@{}l@{}}{\hbox to \dimexpr8.4em+4.6em*9+2\tabcolsep*10\relax{\color{tablegray}\leaders\hbox{\rule{2pt}{0.3pt}\kern2pt}\hfill}} \\
\addlinespace[1pt]
AuditMap + SFT & 48.9 & 57.9 & 53.8 & 70.5 & 79.8 & 66.5 & 70.6 & 53.5 & 62.7 \\
\midrule
\multicolumn{10}{@{}l}{\tablegroup{Gemma-4-31B (thinking)}} \\
Direct & \ensuremath{40.2_{\text{\tiny \textcolor{loss}{(-3.1)}}}} & \ensuremath{31.6_{\text{\tiny \textcolor{gain}{(+20.9)}}}} & \ensuremath{57.0_{\text{\tiny \textcolor{loss}{(-0.6)}}}} & \ensuremath{55.1_{\text{\tiny \textcolor{gain}{(+15.2)}}}} & \ensuremath{42.7_{\text{\tiny \textcolor{gain}{(+33.9)}}}} & \ensuremath{58.1_{\text{\tiny \textcolor{loss}{(-5.5)}}}} & \ensuremath{65.4_{\text{\tiny \textcolor{gain}{(+1.9)}}}} & \ensuremath{41.2_{\text{\tiny \textcolor{gain}{(+13.2)}}}} & \ensuremath{48.9_{\text{\tiny \textcolor{gain}{(+9.5)}}}} \\
Tool Agent & \ensuremath{\textbf{42.3}_{\text{\tiny \textcolor{loss}{(-5.2)}}}} & \ensuremath{32.8_{\text{\tiny \textcolor{gain}{(+19.7)}}}} & \ensuremath{49.2_{\text{\tiny \textcolor{gain}{(+7.2)}}}} & \ensuremath{69.2_{\text{\tiny \textcolor{gain}{(+1.2)}}}} & \ensuremath{52.5_{\text{\tiny \textcolor{gain}{(+24.0)}}}} & \ensuremath{44.8_{\text{\tiny \textcolor{gain}{(+7.7)}}}} & \ensuremath{\textbf{70.8}_{\text{\tiny \textcolor{loss}{(-3.5)}}}} & \ensuremath{43.0_{\text{\tiny \textcolor{gain}{(+11.4)}}}} & \ensuremath{50.6_{\text{\tiny \textcolor{gain}{(+7.8)}}}} \\
Think3D & \ensuremath{41.9_{\text{\tiny \textcolor{loss}{(-4.9)}}}} & \ensuremath{35.2_{\text{\tiny \textcolor{gain}{(+17.3)}}}} & \ensuremath{\textbf{57.3}_{\text{\tiny \textcolor{loss}{(-0.9)}}}} & \ensuremath{49.8_{\text{\tiny \textcolor{gain}{(+20.5)}}}} & \ensuremath{45.2_{\text{\tiny \textcolor{gain}{(+31.4)}}}} & \ensuremath{\textbf{63.5}_{\text{\tiny \textcolor{loss}{(-11.0)}}}} & \ensuremath{68.2_{\text{\tiny \textcolor{loss}{(-0.9)}}}} & \ensuremath{46.5_{\text{\tiny \textcolor{gain}{(+7.9)}}}} & \ensuremath{51.0_{\text{\tiny \textcolor{gain}{(+7.4)}}}} \\
AlloSpatial & \ensuremath{23.7_{\text{\tiny \textcolor{gain}{(+13.3)}}}} & \ensuremath{37.6_{\text{\tiny \textcolor{gain}{(+14.9)}}}} & \ensuremath{50.7_{\text{\tiny \textcolor{gain}{(+5.7)}}}} & \ensuremath{65.7_{\text{\tiny \textcolor{gain}{(+4.6)}}}} & \ensuremath{51.3_{\text{\tiny \textcolor{gain}{(+25.3)}}}} & \ensuremath{60.0_{\text{\tiny \textcolor{loss}{(-7.4)}}}} & \ensuremath{59.4_{\text{\tiny \textcolor{gain}{(+7.9)}}}} & \ensuremath{43.9_{\text{\tiny \textcolor{gain}{(+10.5)}}}} & \ensuremath{49.0_{\text{\tiny \textcolor{gain}{(+9.3)}}}} \\
\cellcolor{oursbg}\textbf{AuditMap} & \cellcolor{oursbg}37.1 & \cellcolor{oursbg}\textbf{52.6} & \cellcolor{oursbg}56.4 & \cellcolor{oursbg}\textbf{70.3} & \cellcolor{oursbg}\textbf{76.6} & \cellcolor{oursbg}52.6 & \cellcolor{oursbg}67.3 & \cellcolor{oursbg}\textbf{54.4} & \cellcolor{oursbg}\textbf{58.4} \\
\midrule
\multicolumn{10}{@{}l}{\tablegroup{GPT-5.6-luna}} \\
Direct & \ensuremath{\textbf{53.8}_{\text{\tiny \textcolor{loss}{(-5.5)}}}} & \ensuremath{26.3_{\text{\tiny \textcolor{gain}{(+25.0)}}}} & \ensuremath{55.3_{\text{\tiny \textcolor{loss}{(-1.7)}}}} & \ensuremath{46.0_{\text{\tiny \textcolor{gain}{(+24.8)}}}} & \ensuremath{46.5_{\text{\tiny \textcolor{gain}{(+21.9)}}}} & \ensuremath{\textbf{59.7}_{\text{\tiny \textcolor{loss}{(-5.8)}}}} & \ensuremath{\textbf{72.0}_{\text{\tiny \textcolor{loss}{(-7.5)}}}} & \ensuremath{50.0_{\text{\tiny \textcolor{loss}{(-2.6)}}}} & \ensuremath{51.2_{\text{\tiny \textcolor{gain}{(+6.1)}}}} \\
Tool Agent & \ensuremath{41.0_{\text{\tiny \textcolor{gain}{(+7.4)}}}} & \ensuremath{34.8_{\text{\tiny \textcolor{gain}{(+16.4)}}}} & \ensuremath{54.3_{\text{\tiny \textcolor{loss}{(-0.7)}}}} & \ensuremath{69.8_{\text{\tiny \textcolor{gain}{(+1.0)}}}} & \ensuremath{55.2_{\text{\tiny \textcolor{gain}{(+13.2)}}}} & \ensuremath{51.0_{\text{\tiny \textcolor{gain}{(+2.9)}}}} & \ensuremath{54.4_{\text{\tiny \textcolor{gain}{(+10.1)}}}} & \ensuremath{43.9_{\text{\tiny \textcolor{gain}{(+3.5)}}}} & \ensuremath{50.5_{\text{\tiny \textcolor{gain}{(+6.7)}}}} \\
Think3D & \ensuremath{49.1_{\text{\tiny \textcolor{loss}{(-0.8)}}}} & \ensuremath{28.2_{\text{\tiny \textcolor{gain}{(+23.1)}}}} & \ensuremath{58.7_{\text{\tiny \textcolor{loss}{(-5.1)}}}} & \ensuremath{57.4_{\text{\tiny \textcolor{gain}{(+13.4)}}}} & \ensuremath{51.9_{\text{\tiny \textcolor{gain}{(+16.5)}}}} & \ensuremath{53.5_{\text{\tiny \textcolor{gain}{(+0.3)}}}} & \ensuremath{67.6_{\text{\tiny \textcolor{loss}{(-3.1)}}}} & \ensuremath{50.9_{\text{\tiny \textcolor{loss}{(-3.5)}}}} & \ensuremath{52.2_{\text{\tiny \textcolor{gain}{(+5.1)}}}} \\
AlloSpatial & \ensuremath{46.3_{\text{\tiny \textcolor{gain}{(+2.0)}}}} & \ensuremath{38.2_{\text{\tiny \textcolor{gain}{(+13.0)}}}} & \ensuremath{\textbf{62.1}_{\text{\tiny \textcolor{loss}{(-8.6)}}}} & \ensuremath{61.6_{\text{\tiny \textcolor{gain}{(+9.2)}}}} & \ensuremath{47.7_{\text{\tiny \textcolor{gain}{(+20.7)}}}} & \ensuremath{53.9_{\text{\tiny \textcolor{gain}{(+0.0)}}}} & \ensuremath{63.2_{\text{\tiny \textcolor{gain}{(+1.3)}}}} & \ensuremath{\textbf{52.6}_{\text{\tiny \textcolor{loss}{(-5.3)}}}} & \ensuremath{53.2_{\text{\tiny \textcolor{gain}{(+4.0)}}}} \\
\cellcolor{oursbg}\textbf{AuditMap} & \cellcolor{oursbg}48.3 & \cellcolor{oursbg}\textbf{51.2} & \cellcolor{oursbg}53.6 & \cellcolor{oursbg}\textbf{70.7} & \cellcolor{oursbg}\textbf{68.4} & \cellcolor{oursbg}53.9 & \cellcolor{oursbg}64.5 & \cellcolor{oursbg}47.4 & \cellcolor{oursbg}\textbf{57.2} \\
\midrule
\multicolumn{10}{@{}l}{\tablegroup{Claude Opus 5}} \\
Direct & \ensuremath{\textbf{59.9}_{\text{\tiny \textcolor{loss}{(-6.3)}}}} & \ensuremath{30.2_{\text{\tiny \textcolor{gain}{(+29.8)}}}} & \ensuremath{64.4_{\text{\tiny \textcolor{gain}{(+2.2)}}}} & \ensuremath{48.0_{\text{\tiny \textcolor{gain}{(+23.7)}}}} & \ensuremath{76.7_{\text{\tiny \textcolor{gain}{(+4.9)}}}} & \ensuremath{67.4_{\text{\tiny \textcolor{gain}{(+4.5)}}}} & \ensuremath{72.3_{\text{\tiny \textcolor{gain}{(+1.6)}}}} & \ensuremath{78.1_{\text{\tiny \textcolor{gain}{(+2.6)}}}} & \ensuremath{62.1_{\text{\tiny \textcolor{gain}{(+7.9)}}}} \\
Tool Agent & \ensuremath{52.6_{\text{\tiny \textcolor{gain}{(+1.0)}}}} & \ensuremath{56.6_{\text{\tiny \textcolor{gain}{(+3.4)}}}} & \ensuremath{62.4_{\text{\tiny \textcolor{gain}{(+4.2)}}}} & \ensuremath{70.5_{\text{\tiny \textcolor{gain}{(+1.1)}}}} & \ensuremath{81.2_{\text{\tiny \textcolor{gain}{(+0.3)}}}} & \ensuremath{70.3_{\text{\tiny \textcolor{gain}{(+1.6)}}}} & \ensuremath{\textbf{76.1}_{\text{\tiny \textcolor{loss}{(-2.2)}}}} & \ensuremath{79.8_{\text{\tiny \textcolor{gain}{(+0.9)}}}} & \ensuremath{68.7_{\text{\tiny \textcolor{gain}{(+1.3)}}}} \\
Think3D & \ensuremath{56.3_{\text{\tiny \textcolor{loss}{(-2.7)}}}} & \ensuremath{33.0_{\text{\tiny \textcolor{gain}{(+27.0)}}}} & \ensuremath{63.0_{\text{\tiny \textcolor{gain}{(+3.6)}}}} & \ensuremath{48.1_{\text{\tiny \textcolor{gain}{(+23.5)}}}} & \ensuremath{65.9_{\text{\tiny \textcolor{gain}{(+15.6)}}}} & \ensuremath{65.5_{\text{\tiny \textcolor{gain}{(+6.5)}}}} & \ensuremath{74.5_{\text{\tiny \textcolor{loss}{(-0.6)}}}} & \ensuremath{72.8_{\text{\tiny \textcolor{gain}{(+7.9)}}}} & \ensuremath{59.9_{\text{\tiny \textcolor{gain}{(+10.1)}}}} \\
AlloSpatial & \ensuremath{54.5_{\text{\tiny \textcolor{loss}{(-0.8)}}}} & \ensuremath{49.2_{\text{\tiny \textcolor{gain}{(+10.8)}}}} & \ensuremath{64.5_{\text{\tiny \textcolor{gain}{(+2.2)}}}} & \ensuremath{49.5_{\text{\tiny \textcolor{gain}{(+22.2)}}}} & \ensuremath{72.0_{\text{\tiny \textcolor{gain}{(+9.6)}}}} & \ensuremath{71.0_{\text{\tiny \textcolor{gain}{(+1.0)}}}} & \ensuremath{69.5_{\text{\tiny \textcolor{gain}{(+4.4)}}}} & \ensuremath{76.3_{\text{\tiny \textcolor{gain}{(+4.4)}}}} & \ensuremath{63.3_{\text{\tiny \textcolor{gain}{(+6.7)}}}} \\
\cellcolor{oursbg}\textbf{AuditMap} & \cellcolor{oursbg}53.6 & \cellcolor{oursbg}\textbf{60.0} & \cellcolor{oursbg}\textbf{66.6} & \cellcolor{oursbg}\textbf{71.6} & \cellcolor{oursbg}\textbf{81.6} & \cellcolor{oursbg}\textbf{71.9} & \cellcolor{oursbg}73.9 & \cellcolor{oursbg}\textbf{80.7} & \cellcolor{oursbg}\textbf{70.0} \\
\bottomrule
\end{tabular}%
}
\end{table*}

\begin{table}[!t]
\centering
\definecolor{gain}{HTML}{67AE6E}
\definecolor{loss}{HTML}{B34A44}
\definecolor{oursbg}{HTML}{EDF4FC}
\caption{\textbf{MindCube-Tiny comparisons.} Accuracy (\%) on 1,050 questions. Tool Agent and AuditMap share the adapted camera tools; external methods retain their own interfaces. Subscripts give AuditMap minus each baseline in percentage points. Bold marks the best completed frozen-model point estimate.}
\label{tab:mindcube}
\resizebox{\columnwidth}{!}{%
\scriptsize
\setlength{\tabcolsep}{2pt}
\renewcommand{\arraystretch}{1.10}
\begin{tabular}{@{}>{\raggedright\arraybackslash}p{8.4em}*{4}{>{\centering\arraybackslash}p{4.6em}}@{}}
\toprule
\tablehead{Method} & \tablehead{Rotation} & \tablehead{Among} & \tablehead{Around} & \tablehead{Overall} \\
\midrule
\multicolumn{5}{@{}l}{\tablegroup{Qwen3.8-27B}} \\
Direct & \ensuremath{89.0_{\text{\tiny \textcolor{gain}{(+3.5)}}}} & \ensuremath{59.5_{\text{\tiny \textcolor{gain}{(+28.2)}}}} & \ensuremath{75.6_{\text{\tiny \textcolor{gain}{(+9.2)}}}} & \ensuremath{69.0_{\text{\tiny \textcolor{gain}{(+19.0)}}}} \\
Tool Agent & \ensuremath{91.5_{\text{\tiny \textcolor{gain}{(+1.0)}}}} & \ensuremath{80.2_{\text{\tiny \textcolor{gain}{(+7.5)}}}} & \ensuremath{79.6_{\text{\tiny \textcolor{gain}{(+5.4)}}}} & \ensuremath{82.2_{\text{\tiny \textcolor{gain}{(+5.7)}}}} \\
Think3D & \ensuremath{31.0_{\text{\tiny \textcolor{gain}{(+61.5)}}}} & \ensuremath{68.5_{\text{\tiny \textcolor{gain}{(+19.2)}}}} & \ensuremath{36.4_{\text{\tiny \textcolor{gain}{(+48.4)}}}} & \ensuremath{53.7_{\text{\tiny \textcolor{gain}{(+34.2)}}}} \\
AlloSpatial & \ensuremath{90.0_{\text{\tiny \textcolor{gain}{(+2.5)}}}} & \ensuremath{64.2_{\text{\tiny \textcolor{gain}{(+23.5)}}}} & \ensuremath{81.2_{\text{\tiny \textcolor{gain}{(+3.6)}}}} & \ensuremath{73.1_{\text{\tiny \textcolor{gain}{(+14.8)}}}} \\
\cellcolor{oursbg}\textbf{AuditMap} & \cellcolor{oursbg}\textbf{92.5} & \cellcolor{oursbg}\textbf{87.7} & \cellcolor{oursbg}\textbf{84.8} & \cellcolor{oursbg}\textbf{87.9} \\
\midrule
\multicolumn{5}{@{}l}{\tablegroup{Qwen3.5-9B}} \\
Direct & \ensuremath{72.0_{\text{\tiny \textcolor{loss}{(-29.0)}}}} & \ensuremath{27.8_{\text{\tiny \textcolor{gain}{(+40.7)}}}} & \ensuremath{51.6_{\text{\tiny \textcolor{gain}{(+12.4)}}}} & \ensuremath{41.9_{\text{\tiny \textcolor{gain}{(+20.7)}}}} \\
Tool Agent & \ensuremath{48.5_{\text{\tiny \textcolor{loss}{(-5.5)}}}} & \ensuremath{64.5_{\text{\tiny \textcolor{gain}{(+4.0)}}}} & \ensuremath{62.4_{\text{\tiny \textcolor{gain}{(+1.6)}}}} & \ensuremath{61.0_{\text{\tiny \textcolor{gain}{(+1.6)}}}} \\
Think3D & \ensuremath{\textbf{74.5}_{\text{\tiny \textcolor{loss}{(-31.5)}}}} & \ensuremath{38.2_{\text{\tiny \textcolor{gain}{(+30.3)}}}} & \ensuremath{60.8_{\text{\tiny \textcolor{gain}{(+3.2)}}}} & \ensuremath{50.5_{\text{\tiny \textcolor{gain}{(+12.1)}}}} \\
AlloSpatial & \ensuremath{\textbf{74.5}_{\text{\tiny \textcolor{loss}{(-31.5)}}}} & \ensuremath{29.0_{\text{\tiny \textcolor{gain}{(+39.5)}}}} & \ensuremath{47.2_{\text{\tiny \textcolor{gain}{(+16.8)}}}} & \ensuremath{42.0_{\text{\tiny \textcolor{gain}{(+20.6)}}}} \\
\cellcolor{oursbg}\textbf{AuditMap} & \cellcolor{oursbg}43.0 & \cellcolor{oursbg}\textbf{68.5} & \cellcolor{oursbg}\textbf{64.0} & \cellcolor{oursbg}\textbf{62.6} \\
\addlinespace[1pt]
\multicolumn{5}{@{}l@{}}{\hbox to \dimexpr8.4em+4.6em*4+2\tabcolsep*5\relax{\color{tablegray}\leaders\hbox{\rule{2pt}{0.3pt}\kern2pt}\hfill}} \\
\addlinespace[1pt]
AuditMap + SFT & 67.0 & 64.8 & 69.2 & 66.3 \\
\midrule
\multicolumn{5}{@{}l}{\tablegroup{Gemma-4-31B (thinking)}} \\
Direct & \ensuremath{92.5_{\text{\tiny \textcolor{gain}{(+0.5)}}}} & \ensuremath{51.7_{\text{\tiny \textcolor{gain}{(+32.7)}}}} & \ensuremath{70.8_{\text{\tiny \textcolor{gain}{(+9.6)}}}} & \ensuremath{64.0_{\text{\tiny \textcolor{gain}{(+21.0)}}}} \\
Tool Agent & \ensuremath{\textbf{95.0}_{\text{\tiny \textcolor{loss}{(-2.0)}}}} & \ensuremath{77.0_{\text{\tiny \textcolor{gain}{(+7.3)}}}} & \ensuremath{\textbf{82.0}_{\text{\tiny \textcolor{loss}{(-1.6)}}}} & \ensuremath{81.6_{\text{\tiny \textcolor{gain}{(+3.4)}}}} \\
Think3D & \ensuremath{91.0_{\text{\tiny \textcolor{gain}{(+2.0)}}}} & \ensuremath{60.3_{\text{\tiny \textcolor{gain}{(+24.0)}}}} & \ensuremath{76.8_{\text{\tiny \textcolor{gain}{(+3.6)}}}} & \ensuremath{70.1_{\text{\tiny \textcolor{gain}{(+15.0)}}}} \\
AlloSpatial & \ensuremath{89.0_{\text{\tiny \textcolor{gain}{(+4.0)}}}} & \ensuremath{53.7_{\text{\tiny \textcolor{gain}{(+30.7)}}}} & \ensuremath{76.8_{\text{\tiny \textcolor{gain}{(+3.6)}}}} & \ensuremath{65.9_{\text{\tiny \textcolor{gain}{(+19.1)}}}} \\
\cellcolor{oursbg}\textbf{AuditMap} & \cellcolor{oursbg}93.0 & \cellcolor{oursbg}\textbf{84.3} & \cellcolor{oursbg}80.4 & \cellcolor{oursbg}\textbf{85.0} \\
\midrule
\multicolumn{5}{@{}l}{\tablegroup{GPT-5.6-luna}} \\
Direct & \ensuremath{75.0_{\text{\tiny \textcolor{gain}{(+6.0)}}}} & \ensuremath{43.3_{\text{\tiny \textcolor{gain}{(+42.3)}}}} & \ensuremath{68.4_{\text{\tiny \textcolor{gain}{(+14.4)}}}} & \ensuremath{55.3_{\text{\tiny \textcolor{gain}{(+28.8)}}}} \\
Tool Agent & \ensuremath{78.5_{\text{\tiny \textcolor{gain}{(+2.5)}}}} & \ensuremath{83.8_{\text{\tiny \textcolor{gain}{(+1.8)}}}} & \ensuremath{\textbf{88.4}_{\text{\tiny \textcolor{loss}{(-5.6)}}}} & \ensuremath{83.9_{\text{\tiny \textcolor{gain}{(+0.2)}}}} \\
Think3D & \ensuremath{79.0_{\text{\tiny \textcolor{gain}{(+2.0)}}}} & \ensuremath{45.3_{\text{\tiny \textcolor{gain}{(+40.3)}}}} & \ensuremath{68.8_{\text{\tiny \textcolor{gain}{(+14.0)}}}} & \ensuremath{57.3_{\text{\tiny \textcolor{gain}{(+26.8)}}}} \\
AlloSpatial & \ensuremath{71.5_{\text{\tiny \textcolor{gain}{(+9.5)}}}} & \ensuremath{43.3_{\text{\tiny \textcolor{gain}{(+42.3)}}}} & \ensuremath{68.0_{\text{\tiny \textcolor{gain}{(+14.8)}}}} & \ensuremath{54.6_{\text{\tiny \textcolor{gain}{(+29.5)}}}} \\
\cellcolor{oursbg}\textbf{AuditMap} & \cellcolor{oursbg}\textbf{81.0} & \cellcolor{oursbg}\textbf{85.7} & \cellcolor{oursbg}82.8 & \cellcolor{oursbg}\textbf{84.1} \\
\midrule
\multicolumn{5}{@{}l}{\tablegroup{Claude Opus 5}} \\
Direct & \ensuremath{\textbf{96.5}_{\text{\tiny \textcolor{loss}{(-4.5)}}}} & \ensuremath{68.0_{\text{\tiny \textcolor{gain}{(+23.2)}}}} & \ensuremath{79.6_{\text{\tiny \textcolor{gain}{(+11.6)}}}} & \ensuremath{76.2_{\text{\tiny \textcolor{gain}{(+15.1)}}}} \\
Tool Agent & \ensuremath{90.0_{\text{\tiny \textcolor{gain}{(+2.0)}}}} & \ensuremath{89.8_{\text{\tiny \textcolor{gain}{(+1.3)}}}} & \ensuremath{89.6_{\text{\tiny \textcolor{gain}{(+1.6)}}}} & \ensuremath{89.8_{\text{\tiny \textcolor{gain}{(+1.5)}}}} \\
Think3D & \ensuremath{91.5_{\text{\tiny \textcolor{gain}{(+0.5)}}}} & \ensuremath{87.8_{\text{\tiny \textcolor{gain}{(+3.3)}}}} & \ensuremath{90.8_{\text{\tiny \textcolor{gain}{(+0.4)}}}} & \ensuremath{89.2_{\text{\tiny \textcolor{gain}{(+2.1)}}}} \\
AlloSpatial & \ensuremath{96.0_{\text{\tiny \textcolor{loss}{(-4.0)}}}} & \ensuremath{83.5_{\text{\tiny \textcolor{gain}{(+7.7)}}}} & \ensuremath{89.2_{\text{\tiny \textcolor{gain}{(+2.0)}}}} & \ensuremath{87.2_{\text{\tiny \textcolor{gain}{(+4.1)}}}} \\
\cellcolor{oursbg}\textbf{AuditMap} & \cellcolor{oursbg}92.0 & \cellcolor{oursbg}\textbf{91.2} & \cellcolor{oursbg}\textbf{91.2} & \cellcolor{oursbg}\textbf{91.3} \\
\bottomrule
\end{tabular}%
}
\end{table}

\subsection{Main Results}
\Cref{tab:benchmark,tab:mindcube} evaluate complete systems with matched backbones.
On VSI-Bench-Debiased, AuditMap achieves the highest average score among the compared frozen-model systems with four of the five backbones.
Qwen3.8-27B AuditMap reaches 68.1\%, 14.4 percentage points above Direct, 10.3 above AlloSpatial, and 6 points over Opus 5 baseline.
Its strengths extend across numerical measurement and multiple-choice reasoning: AuditMap leads on absolute distance, room size, and relative direction across all five backbones.
These tasks require connecting visual observations with geometric measurements, matching the focus of our auditing procedure.

On MindCube-Tiny, AuditMap obtains the highest overall accuracy of all five backbones and leads the Among category with every backbone.
The latter requires relating objects across multiple views.
GPT-5.6-luna improves over Direct by 28.8 percentage points overall, showing that the system's advantages also extend to sparse multi-view inputs.

\paragraph{Supervised trace training.}
We collect Qwen3.8-27B AuditMap rollouts on VSI-590K-derived training questions~\cite{cambrians}, with scenes disjoint from validation, VSI, and ReVSI test. Reference answers are used offline to retain correct choices or numerical MRA of at least 0.5.
The 1,684 retained training episodes yield 31,329 agent-call examples pairing actual requests with complete reasoning and tool arguments; auditor localization calls are not training targets.
We train Qwen3.5-9B for one epoch on response tokens, with threefold weight on tool-call tokens. We also trained one variant using the 64 frame Direct as teacher, \cref{tab:sft_trace_source_main} shows the comparison. On the matched VSI-Bench-Debiased subset, the AuditMap teacher trained system reaches 62.7\%, compared with 48.1\% for pretrained Direct, and outperforms the other variant by a large margin.
Checkpoint selection uses the disjoint validation split; \cref{sec:sft_details} gives the full training settings.
\begin{table}[t]
\centering
\caption{Qwen3.5-9B trained on equal amounts of successful Direct or AuditMap traces. Scores (\%) use task-macro averaging on VSI-Bench-Debiased and question averaging on MindCube-Tiny. }
\label{tab:sft_trace_source_main}
\tableformat
\setlength{\tabcolsep}{3pt}
\begin{tabular*}{\linewidth}{@{\extracolsep{\fill}}lrr@{}}
\toprule
\tablehead{Variant} & \tablehead{\shortstack{VSI-Bench-\\Debiased}} & \tablehead{MindCube-Tiny} \\
\midrule
Direct (64 frames) + SFT & 55.2 &49.8 \\
AuditMap + SFT & 62.7 & 66.3 \\
\bottomrule
\end{tabular*}
\end{table}

\subsection{Ablations}
\label{sec:core_ablation}
We examine the contributions of measurement auditing and re-observation, trace correction, and persistent memory to QA accuracy.
We use frozen Qwen3.8-27B and a task-stratified sample of 989 VSI-Bench-Debiased questions drawn with seed 0.
Starting from the full AuditMap, we first disable trace correction: later accepted measurements are added to the ongoing conversation without replacing earlier failed responses or regenerating reasoning.
We then disable guided re-observation as well, so the auditor still checks requested measurements but no longer searches for a better view after a failed check, leaving the evidence blank. Finally, the recipte regresses to Tool Agent baseline without auditing itself. To isolate memory retention, a separate variant keeps full auditing, re-observation, and trace correction but removes stored object records, memory retrieval, and map summaries; the agent relies on its active conversation and must retrieve observations again if trace correction removes them.

\begin{table}[t]
\centering
\caption{Overall paired protocol comparison on 989 VSI-Bench-Debiased questions with Qwen3.8-27B. Avg. averages all eight tasks. The first four rows successively remove trace correction and re-observation.}
\label{tab:core_ablation}
\tableformat
\setlength{\tabcolsep}{3pt}
\begin{tabular*}{\linewidth}{@{\extracolsep{\fill}}lrl@{}}
\toprule
\tablehead{Protocol} & \tablehead{Avg. (\%)} & \tablehead{Difference} \\
\midrule
AuditMap & \scoreci{68.6}{-1.5}{+2.3} & --- \\
w/o trace correction & \scoreci{66.4}{-1.5}{+1.1} & -2.2\\
w/o re-observation & \scoreci{62.1}{-2.1}{+1.5} & -4.3\\
w/o auditing (Tool Agent) & \scoreci{59.4}{-2.6}{+2.8} & -2.7\\
\addlinespace[2pt]
\hline
AuditMap w/o map & \scoreci{62.3}{-2.1}{+1.3} & --- \\
\bottomrule
\end{tabular*}
\end{table}

\Cref{tab:core_ablation} shows that removing trace correction lowers the average score by 2.2 percentage points, and additionally removing re-observation costs a further 4.3.
Removing persistent memory from full AuditMap lowers the score by 6.3 points, supporting its contribution to continued reasoning and correction.
Separately, disabling only the absolute-distance check tests the contribution of task-specific distance feedback; Supp.~\cref{tab:distance_check} reports a mean gain of 0.9 points.

\subsection{Reusing Persistent Map across tasks}
\label{sec:transfer}
We test whether evidence gathered for one spatial question can reduce repeated measurements on other questions about the same video.
Using Qwen3.8-27B, we evaluate two disjoint sets of 64 VSI-590K~\cite{cambrians}, with six questions covering different spatial tasks per scene.
We compare initializing a fresh map for every question with answering the six questions sequentially in randomized order using a shared map updated after each rollout.
Both conditions use the same tools, auditing settings, and per-question budgets.
In the shared-map condition, the first question starts with an empty map; subsequent questions inherit scene observations and accepted object records, including their positions, frames, and timestamps.

Map reuse reduces measurement-tool calls by approximately 20\% across the six questions.
This reduction indicates that accepted object records can serve different spatial tasks, avoiding repeated 3D measurements for objects shared across questions.
The map therefore allows later questions to reuse scene evidence while the agent gathers and audits additional observations needed for the current question.

\section{Conclusion and Future Work}
\label{sec:conclusion}
We introduce AuditMap, a spatial video agent that checks spatial measurement queries against observation, retains accepted and unresolved evidence outside the conversation, and can correct an earlier response when later observations resolve a failure. Evaluation on five backbones and two spatial benchmarks demonstrates advantages of AuditMap against strong baselines. And successful teacher trajectories support supervised training of a smaller agent. We also demonstrate that reusing the persistent map across different questions for the same video can reduce tool-usage. However, one limitation is that not every tool and agentic step is self-auditable; we regard it as a future work to build VLM agents that can produce rollout traces that can be audited at every atomic step.

{
    \small
    \bibliographystyle{ieeenat_fullname}
    \bibliography{main}
}

\maketitlesupplementary
\appendix
\setcounter{figure}{0}
\setcounter{table}{0}
\setcounter{equation}{0}
\renewcommand{\thefigure}{A\arabic{figure}}
\renewcommand{\thetable}{A\arabic{table}}
\renewcommand{\theequation}{A\arabic{equation}}
\renewcommand{\theHfigure}{A\arabic{figure}}
\renewcommand{\theHtable}{A\arabic{table}}
\renewcommand{\theHequation}{A\arabic{equation}}

\section{Preliminary Diagnosis Details}
\label{sec:diagnosis_appendix}

\subsection{Grounding and Trace Editing}
The three unaudited ReAct agents~\cite{react} share spatial tools and reconstructed room coordinates and answer the same 336 registered ARKitScenes relative-direction questions.
We inspect the positions passed to the final viewpoint computation: the object to stand near, the object to face, and the target.
A position is on target when it lies inside an annotated box of its named category, expanded by 0.5\,m.
Traces with all three roles checkable yield the denominators in \cref{fig:diagnosis_frequency} of the main paper; Direct has no tool inputs and is evaluated only by its answers. These are retrospective benchmark diagnostics, not a held-out development evaluation.

\paragraph{Diagnostic registration.}
We register confident reconstructed points to the ARKitScenes annotation mesh using trimmed nearest-neighbor alignment. Both frames are gravity-aligned: the fit searches yaw, translation, and a small scale grid from 0.85 to 1.2. Remaining room symmetries are resolved using occupancy of annotated boxes, independently of agent clicks and answers. The resulting transform is used only to label positions and construct offline trace interventions; no GT registration enters online AuditMap. Box membership tests category-level 3D consistency and can reflect reconstruction or registration error as well as a wrong click.

For trace editing, we select questions with an editable final viewpoint call and one annotated instance of each queried category. Unlike the grounding table, this screening does not require all three original positions to have a matched role-level check. Each comparison uses a forced-answer continuation in both arms; its unedited accuracy is therefore not the original rollout accuracy.
Repair replaces off-target room-coordinate vectors with registered GT box centers, updates matching copies in tool replies, reasoning, and call inputs, and recomputes the viewpoint reply using the original reconstruction.
The control retains the unedited trace; both conditions request a final answer with further tool use disabled.
Corruption instead replaces an initially grounded target position with another object's position that changes the geometric direction.
\Cref{tab:diag_trace_replay} reports all three models under both interventions; these GT-assisted tests diagnose dependence on recorded measurements.
Recorded responses without a final answer count as incorrect; one GPT API failure is excluded from the paired repair set.
Grounding and trace-edit eligibility differ, so their denominators are reported separately.

\begin{table*}[t]
\centering
\caption{Paired GT-guided trace edits. Counts and accuracies refer to the same questions in the unedited and edited conditions.}
\label{tab:diag_trace_replay}
\tableformat
\begin{tabular*}{\linewidth}{@{\extracolsep{\fill}}llrrr@{}}
\toprule
\tablehead{Backbone} & \tablehead{Edit} & \tablehead{Pairs} & \tablehead{Unedited correct} & \tablehead{Edited correct} \\
\midrule
Qwen3.8-27B & Repair & 165 & \countpct{126}{76.4} & \countpct{138}{83.6} \\
GPT-5.6-luna & Repair & 242 & \countpct{150}{62.0} & \countpct{190}{78.5} \\
Claude Opus 5 & Repair & 209 & \countpct{151}{72.2} & \countpct{188}{90.0} \\
\midrule
Qwen3.8-27B & Corrupt & 70 & \countpct{66}{94.3} & \countpct{15}{21.4} \\
GPT-5.6-luna & Corrupt & 38 & \countpct{33}{86.8} & \countpct{12}{31.6} \\
Claude Opus 5 & Corrupt & 107 & \countpct{106}{99.1} & \countpct{39}{36.4} \\
\bottomrule
\end{tabular*}
\end{table*}

\subsection{Auditing and Re-observation}
A separate frozen training-side Qwen3.8-27B diagnostic collection supplies 1,581 clicks with both registered GT labels and matched initial audit results: 581 off target and 1,000 on target under the same 0.5\,m tolerance.
The auditor receives the target name and unmarked source frame, with thinking disabled and temperature zero.
It checks predicted-box containment and reconstruction confidence; \cref{tab:diag_checks} separates its outcomes by the GT label.
The source contains 589 off-target and 1,017 on-target clicks with GT labels; missing audit logs exclude eight and seventeen, respectively. Thus the 1,000 on-target denominator results from log matching, not a 1,000-click cutoff in this analysis.

\begin{table}[t]
\centering
\caption{Initial audit outcomes by GT grounding. Entries give counts with grey percentage subscripts.}
\label{tab:diag_checks}
\tableformat
\begin{tabular*}{\linewidth}{@{\extracolsep{\fill}}lrr@{}}
\toprule
\tablehead{Outcome} & \tablehead{Off target} & \tablehead{On target} \\
\midrule
Target not visible & \countpct{239}{41.1} & \countpct{105}{10.5} \\
Unusable depth & \countpct{178}{30.6} & \countpct{165}{16.5} \\
Outside box & \countpct{109}{18.8} & \countpct{130}{13.0} \\
Accepted & \countpct{55}{9.5} & \countpct{600}{60.0} \\
\midrule
Total & 581 & 1,000 \\
\bottomrule
\end{tabular*}
\end{table}

The separate recovery probe uses 354 visibility-rejected clicks and does not require a matched initial-audit log. It uses the same 241 off-target and 113 on-target clicks for both localization procedures; this eligibility differs from the initial-audit table, so those counts are not interchangeable.
Eight candidate keyframes are taken nearest offsets of 1, 2, 4, and 6 seconds before and after the original view; duplicate and original keyframes are removed.
The auditor first selects a tile from this labeled grid.
Grid localization returns a box from that tile; full-frame localization predicts a new box on the selected original image.
Both sample a point with reconstruction confidence at least 0.5 inside the predicted box.
\Cref{tab:diag_recovery} reports output coverage and the on-target fraction among produced points separately.

\begin{table}[t]
\centering
\caption{Re-observation after a visibility rejection. Outputs divide produced points by attempted clicks; on-target rates condition on those outputs.}
\label{tab:diag_recovery}
\tableformat
\setlength{\tabcolsep}{3pt}
\begin{tabular*}{\linewidth}{@{\extracolsep{\fill}}llrr@{}}
\toprule
\tablehead{Original click} & \tablehead{Localization} & \tablehead{Outputs} & \tablehead{On target} \\
\midrule
Off target & Grid & 159/241 & \countpct{59/159}{37.1} \\
 & Full frame & 114/241 & \countpct{93/114}{81.6} \\
On target & Grid & 83/113 & \countpct{45/83}{54.2} \\
 & Full frame & 67/113 & \countpct{64/67}{95.5} \\
\bottomrule
\end{tabular*}
\end{table}

\section{Tools and Audit Implementation}
\label{sec:audit_implementation}

\subsection{Tool Interface and Packages}
\label{sec:tool_interface}

\paragraph{Implementation packages.}
We implement the tool functions in our \texttt{svh} Python package and register them with the official MCP Python SDK (\texttt{mcp}).
OpenCV (\texttt{cv2}) decodes, resizes, crops, and encodes video frames.
The geometric tools query reconstructions produced by \texttt{pi3.models.pi3x.Pi3X} from the official $\pi^3$ package~\cite{pi3}, using the \texttt{yyfz233/Pi3X} checkpoint and PyTorch for offline inference.
NumPy implements point and coordinate queries, SciPy supports geometric processing, and Pillow renders geometric views and the persistent map.
Our map module stores object records and audit outcomes in JSON alongside image artifacts.
Target localization uses a separate call without the agent's reasoning to the actor's VLM checkpoint. The localization prompt requests every visible instance of the named object as boxes normalized to 0--1,000, or a not-visible response. It never includes the proposed click, question answer, or actor reasoning; thinking is disabled and temperature is zero. Raw box coordinates are normalized to $[0,1]$ before the containment test.
The static actor and localization prompt components accompany the manuscript in \texttt{prompts/auditmap\_spatial.json}.
The spatial agent follows ReAct~\cite{react} and uses the Codex CLI (\texttt{@openai/codex}) with our model gateway; the tool server communicates with it over MCP.

\paragraph{Geometric and temporal addressing.}
Each video is reconstructed once from approximately 96 temporally sampled keyframes; the rollout queries this cache on CPU.
The cache contains dense points, confidence values, camera poses, and timestamps.
Geometric queries use the nearest reconstructed keyframe and report the timestamp actually used.
Tools share a gravity-aligned room frame: $x$ and $y$ lie in the horizontal plane, and $z$ is height above the estimated floor. Distances use Pi3X's predicted metric scale. The tools report camera and ceiling heights as physical-plausibility indicators; they do not fit scene scale from GT or independently certify metric accuracy.
Frame times are expressed in seconds, and image coordinates are normalized to $[0,1]$, with the origin at the upper-left corner.
\Cref{tab:tool_interface} lists the exposed functions.
For MindCube, the existing map additionally shows camera positions and facings; two extra functions report relative camera motion and left/right/back facing relations. Tool Agent and AuditMap share these interfaces. For Video-MME and ChartQA, \texttt{point\_at} replaces the 3D click query, preserving named visual auditing and a 2D persistent map without a reconstruction.

\begin{table*}[t]
    \centering
    \caption{\textbf{Agent tool interface.}
    Custom wrappers expose video information and frame access, 3D measurements and geometric views, the persistent map, and audit status and answer submission.
    Geometric views include structured metadata; failed click audits withhold the proposed measurement.}
    \label{tab:tool_interface}
    \tableformat
    \begin{tabular}{@{}p{0.24\textwidth}p{0.27\textwidth}p{0.45\textwidth}@{}}
        \toprule
\tablehead{Tool} & \tablehead{Main inputs} & \tablehead{Output or state update} \\
        \midrule
        \multicolumn{3}{@{}l}{\tablegroup{Video access and overview: OpenCV and custom wrappers}}\\
        \texttt{video\_info} & None & Video metadata and a 64-frame overview.\\
        \texttt{replay} & Time interval, frame count & Uniformly sampled frames from the requested interval.\\
        \texttt{get\_frame} & Timestamp or frame index & Source frame and its timestamp.\\
        \texttt{zoom} & Timestamp, normalized crop & Magnified crop and source coordinates.\\
        \texttt{describe\_video} & Inventory and layout text & Stores the agent's overview in the persistent map.\\
        \addlinespace[2pt]
        \multicolumn{3}{@{}l}{\tablegroup{Geometry: cached Pi3X points, NumPy/SciPy queries, and Pillow rendering}}\\
        \texttt{point\_to\_3d} & Timestamp, click, target name & Audited room-coordinate point and depth confidence.\\
        \texttt{depth\_overlay} & Timestamp & Camera-distance overlay and confidence mask.\\
        \texttt{scaled\_frame} & Timestamp, spacing & Distance contours and a visible-floor grid.\\
        \texttt{birdseye\_map} & Optional marked points & Top-down reconstruction, metric grid, and spatial extents.\\
        \texttt{elevation\_slice} & Height interval & Top-down view of points in the selected height band.\\
        \texttt{standpoint\_view} & Standpoint, facing point, targets & Reoriented plan with target bearings and sides.\\
        \texttt{locate\_in\_frames} & 3D point, result count & Matching keyframe times and normalized image locations.\\
        \addlinespace[2pt]
        \multicolumn{3}{@{}l}{\tablegroup{Persistent map: custom JSON records and Pillow rendering}}\\
        \texttt{map\_view} & None & Timeline, stored views, and object metadata.\\
        \texttt{map\_write} & Structured patch & Updates anchors and object records; reports changes.\\
        \texttt{map\_zoom} & Anchor identifier & Full-size stored views for one stored timestamp.\\
        \addlinespace[2pt]
        \multicolumn{3}{@{}l}{\tablegroup{Audit and output: AuditMap auditor}}\\
        \texttt{audit\_status} & None & Pending and resolved audit records.\\
        \texttt{submit\_answer} & Proposed answer & Records the answer or requests a consistency revision.\\
        \texttt{point\_at} & Timestamp, click, target name & Audited 2D observation for the non-spatial evaluations.\\
        \addlinespace[2pt]
        \multicolumn{3}{@{}l}{\tablegroup{Additional MindCube functions}}\\
        \texttt{camera\_motion} & Two view timestamps & Relative camera translation and rotation.\\
        \texttt{view\_relations} & Reference-view timestamp & Which view faces left, right, or back from that view.\\
        \bottomrule
    \end{tabular}
\end{table*}

\paragraph{Metric scale.}
\label{sec:metric_scale}
We compare the reconstructions' metric scale with the metric ground-truth meshes of ARKitScenes~\cite{arkitscenes} on all ARKitScenes test videos.
Each reconstruction is aligned to its mesh in the room frame by yaw, translation, and a scale factor $s$ that maps reconstruction lengths to ground truth; $s$ is scanned from 0.70 to 1.40 and chosen by the 80th-percentile point-to-mesh distance. Registration is reliable for 95\% of the videos, where the optimum lies inside the scanned range and agrees within 0.03 with a 5\,cm-inlier criterion.
On these videos, the median scale is 0.989 (interquartile range 0.945--1.030), so Pi3X's metric scale shows no systematic bias. ScanNet and ScanNet++ videos are not measured because their ground-truth geometry is not available to us.

\subsection{Audit Procedure}

\paragraph{Available information.}

\begin{table*}[t]
    \centering
    \caption{\textbf{Auditor prompts.} Verbatim system prompts of the auditor's VLM calls. Each user message is \texttt{Object: $\langle o\rangle$} followed by one image: the unmarked source frame for localization, or a lettered grid of neighboring keyframes for the search.}
    \label{tab:auditor_prompts}
    \tableformat
    \begin{tabular}{@{}p{0.2\textwidth}p{0.76\textwidth}@{}}
        \toprule
        \tablehead{Call} & \tablehead{System prompt} \\
        \midrule
        Localization & \texttt{Find every instance of the named object in the image. Reply with ONE JSON object and nothing else: \{"boxes": [[x0, y0, x1, y1], ...]\} with one box per visible instance, coordinates normalised to 0..1000 (origin top-left), or \{"not\_visible": true\} if it is not visible.}\\
        Nearby-view search & \texttt{The image is a grid of frames from one indoor video. Each tile has a letter label in a dark bar above it. Find the named object. Reply with ONE JSON object and nothing else: \{"tile": "\textless{}letter\textgreater{}", "box": [x0, y0, x1, y1]\} for the tile where the object is most clearly and fully visible, the box in THAT tile's own image coordinates normalised to 0..1000 (origin top-left of the tile picture, below its label bar), or \{"not\_visible": true\} if no tile shows it.}\\
        \bottomrule
    \end{tabular}
\end{table*}
Point audits use the object name supplied by the agent and its selected frame. Checks of unresolved objects and trace correction apply to objects named in the question, matched by name against the question text. The benchmark task-type field enables the optional absolute-distance check; GT boxes, instance identities, and reference answers are never exposed online. The box margin, confidence threshold, temporal windows, and answer tolerance are fixed heuristic constants shared across the reported backbones.

\paragraph{Localization and depth.}
For localization, the auditor's VLM call receives the object name and unmarked source frame, and predicts normalized bounding boxes without the proposed click or the agent's reasoning.
A candidate click is accepted when it falls inside a predicted box expanded by 0.02 in normalized image coordinates and its normalized reconstruction confidence is at least 0.5.
For an unusable click, AuditMap searches points inside a localized box, starting at its center, for a replacement that meets the same confidence threshold.
Temporal recovery first searches keyframes within 3 seconds of the failed view, then keyframes between 3 and 6 seconds away.
The local recovery limit is two charged retries; repeated clicks within 0.5 seconds of a rejected view without recovered evidence are withheld without consuming a retry.
Failed recovery reuses a prior accepted position for the same target when available, or retains the target as unresolved for later search.
For an unresolved target, the auditor checks subsequent \texttt{get\_frame} results, up to six localization calls per target; a localized point with usable depth can be accepted without another agent click.

\paragraph{Retry control and auditor failures.}
While an audit requests another click, the harness blocks other measurement calls and final answer submission; frame access and map tools remain available.
If the auditor's VLM call fails or its reply cannot be parsed, the measurement is marked unverified and is not stored as accepted.

\paragraph{Trace correction and resource accounting.}
AuditMap permits at most one restart per rollout.
It is skipped if the earlier failed response is absent from the current history or if any agent resource use reaches 75\% of its corresponding cap.
When a restart is skipped, the accepted position remains usable in the ongoing trace.
When applied, the replacement names the accepted position and its later observation time, retaining the original request and preceding messages while removing later messages from the active context.
The current map is retained, and the agent's counters for tools, elapsed time, and cumulative input/output tokens are not reset.
The auditor's localization calls use a separate gateway session and are not charged to the agent's token counter.

\paragraph{Absolute-distance check.}
The benchmark task type enables this question-specific check when accepted observations and depth points are available for both named objects. Reference distances are never supplied to the auditor.
For each localized box, we filter low-confidence depth points and require at least 20 points.
We keep the object's depth layer: points whose distance to the camera lies within $\max(0.35\,\mathrm{m},\,0.25\,m_c)$ of $m_c$, the median camera distance over the central 40\% of the box.
When both boxes lie on the same keyframe, each first excludes the pixels of the other; a filter that would leave fewer than 20 points is skipped.
Each resulting point set is subsampled to at most 1,500 points with a fixed random seed.
Let $P_1$ and $P_2$ be these room-coordinate point sets, and let $\delta_{(k)}(A\!\to\!B)$ be the $k$-th smallest distance from a point of $A$ to its nearest point in $B$; the estimated distance is
\begin{equation}
    d=\max\bigl(\delta_{(10)}(P_1\!\to\!P_2),\ \delta_{(10)}(P_2\!\to\!P_1)\bigr),
\end{equation}
so that up to nine stray points of either object cannot set it.
\Cref{tab:distance_check} reports its effect.
The estimate is rounded to 0.001\,m.
For the agent's distance answer $\hat d$, one revision is requested when
$|\hat d-d|/\max(d,0.1\,\mathrm{m})>0.3$.
This is a consistency check against reconstructed points within localized boxes; the estimate is not a GT measurement.

\paragraph{Map summary.}
AuditMap inserts one current text summary of the persistent map into the latest user message, with a 16,000-character limit.
The summary contains the overview, timestamped views, object records, and recent tool and audit outcomes.
Earlier images are removed from active context, while the original images and complete records remain in the persistent map for retrieval.
Distances between click points are omitted from the summary because the distance tasks request measurements between object surfaces.
The limit applies to this map summary, rather than the complete conversation or cumulative inference cost.

\paragraph{Map updates.}
At the start of a rollout, the agent views a 64-frame overview and records an object inventory, estimated first-appearance times, and a layout description.
Manually written positions are retained only when they lie within 0.3\,m of an accepted measurement.
The final protocol merges an audit update into the object registered by that click, or into an existing object within 0.05\,m when available.
Object records that passed the audit are associated with their observing frames and retain a flag indicating acceptance. Distinct agent-assigned identifiers can retain multiple instances of one category; the box gate checks consistency with the supplied name or description, not GT instance identity.
Each episode initializes its map after claiming its question, preventing another shard worker from resetting an active map.
Automatic per-frame captions are disabled in the evaluated AuditMap implementation.

\subsection{Recorded Persistent Maps}
\label{sec:completed_maps}

\begin{figure*}[t]
    \centering
    \begin{subfigure}{\textwidth}
        \centering
        \includegraphics[width=\textwidth]{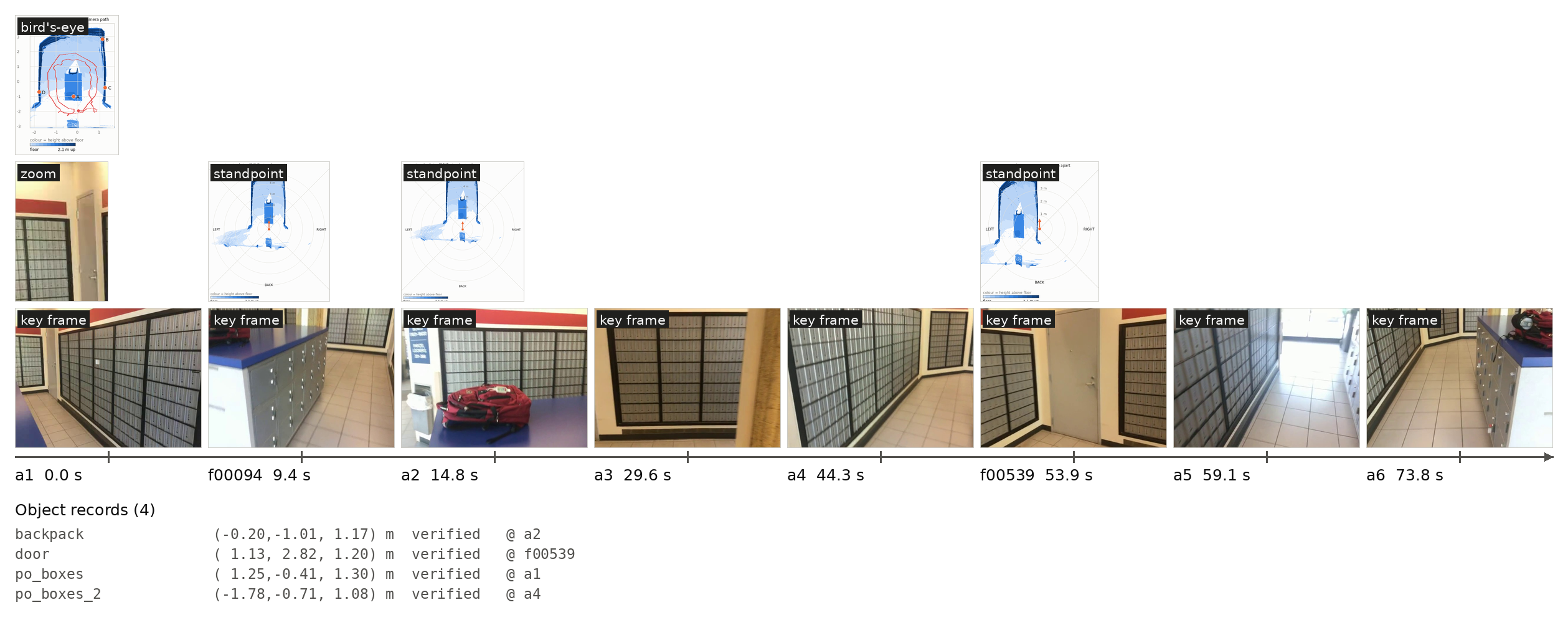}
        \caption{Final persistent map of a mail room.}
        \label{fig:full_cognitive_hotel}
    \end{subfigure}
    \vspace{4pt}
    \begin{subfigure}{\textwidth}
        \centering
        \includegraphics[width=\textwidth]{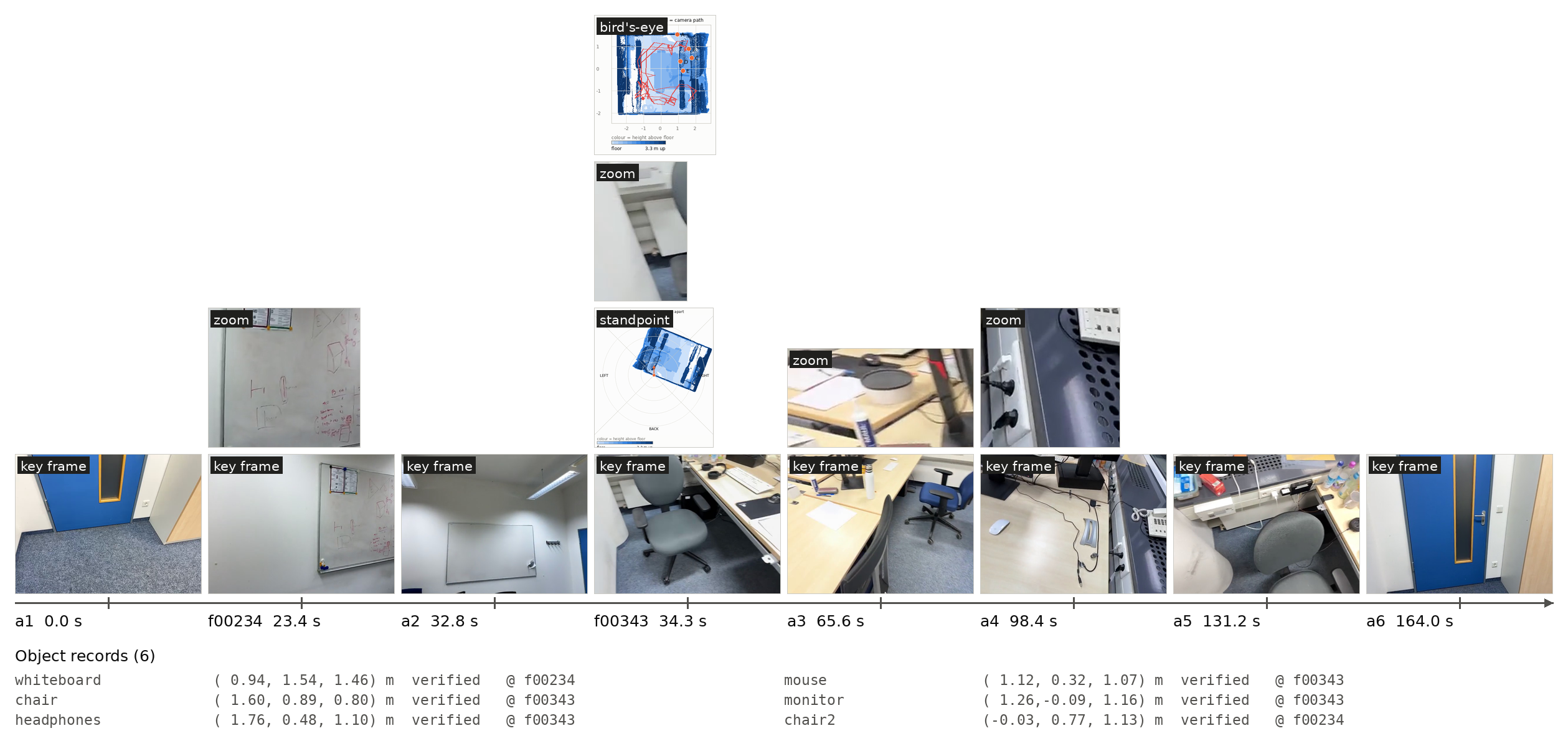}
        \caption{Final persistent map of an office room.}
        \label{fig:full_cognitive_living}
    \end{subfigure}
    \caption{Final persistent maps of two archived AuditMap rollouts. Frames form a timestamped timeline, with geometric views above their observing anchors and object records below.}
    \label{fig:full_cognitive_maps}
\end{figure*}

\Cref{fig:full_cognitive_maps} shows the final persistent maps of two archived rollouts, rendered from their saved records. Frames form a timestamped timeline, with geometric views above their observing anchors and object records below, each with its position, audit status, and observing anchor. These examples are separate from the schematic illustration in \cref{fig:cognitive_map}.

\section{Experimental Details and Additional Results}
\label{sec:experiment_details}

\subsection{Benchmark Protocols}
\label{sec:main_table_protocol}
\paragraph{Inputs and scoring.}
VSI-Bench-Debiased uses the fixed 2,362-question list from the official lmms-eval subset~\cite{lmmseval}; MindCube-Tiny uses its official 1,050 questions and choices.
Numerical answers use MRA and choice answers use accuracy. All tables report raw predictions: no learned numerical-answer adjustment or GT-derived scale correction is applied. Historical training-fit calibration is excluded from these results.
VSI averages eight task means after averaging relative-direction difficulty levels; MindCube averages individual questions.
All methods use the same benchmark scorer and normalized final-answer extraction.
Unparsable or unfinished outputs retain the source report's zero score; infrastructure failures are recorded separately, and successful execution retries replace failed attempts without selection by answer correctness.

MindCube views are encoded as lossless one-frame-per-second videos, with image $k$ at $k-1$ seconds.
Tool Agent and AuditMap use the same multi-image tools: camera positions and facing on the map, camera-relative motion, and left/right/back view relations.
The modification is disabled for VSI-Bench-Debiased; external methods retain their own interfaces.
Of 534 view groups, 530 have cached Pi3X geometry; the remaining four retain image access.

\paragraph{Implementations and decoding.}
AuditMap uses merged object records and frame-associated audit updates.
Tool Agent is the tool-using baseline with auditing and the persistent map disabled.

Local models run through vLLM~\cite{vllm} with their frozen thinking and image-processing settings.
GPT-5.6-luna uses medium reasoning effort; Claude Opus 5 uses summarized thinking.
The auditor requests Opus boxes in image pixels and converts them to normalized coordinates; GPT's auditor calls allow 4,000 output tokens.

Think3D uses \texttt{spagent} commit \texttt{7422d9d}, 32 input frames, temperature 1.0, and at most three rendering rounds for local models or two for API models.
Its adapter corrects image encoding and BGR/RGB handling, expands thinking-model output limits, and adds the shared numerical-answer instruction.
Opus uses native thinking without an instruction to print reasoning tags. Neutral filenames prevent viewpoint labels from entering two-view prompts.

AlloSpatial uses \texttt{world2mind} commit \texttt{5731a63}, DA3-Giant~\cite{da3}, SAM3~\cite{sam3}, and temperature zero.
Video prompts contain 32 uniformly sampled frames plus the final frame; perception tools can access up to 60 frames.
Transport adapters preserve images and tool requests, handling API message formats and resizing only images that exceed service limits. The final answer tag is scored by the shared benchmark implementation.

\paragraph{Additional spatial benchmarks.}
\Cref{tab:spatial_raw} reports full VSI-Bench and ReVSI-Tiny results with native scoring.
Qwen3.8 and Gemma use 5,130 VSI questions and 1,093 ReVSI questions with all-frame annotations.
The 9B comparison uses 5,083 matched VSI questions and all 1,093 ReVSI questions.
ReVSI averages seven task means, first averaging its two relative-direction levels.

\begin{table}[t]
\centering
\caption{Additional spatial evaluations. Uncalibrated task-averaged scores; 9B Direct and SFT use matched question sets.}
\label{tab:spatial_raw}
\tableformat
\begin{tabular*}{\linewidth}{@{\extracolsep{\fill}}lrr@{}}
\toprule
\tablehead{Method} & \tablehead{VSI-Bench} & \tablehead{ReVSI-Tiny} \\
\midrule
\multicolumn{3}{@{}l}{\tablegroup{Qwen3.8-27B}} \\
Direct & 0.580 & 0.544 \\
Tool Agent & 0.644 & 0.648 \\
AuditMap & 0.704 & 0.769 \\
\midrule
\multicolumn{3}{@{}l}{\tablegroup{Gemma-4-31B}} \\
Direct & 0.525 & 0.511 \\
Tool Agent & 0.534 & 0.522 \\
AuditMap & 0.618 & 0.685 \\
\midrule
\multicolumn{3}{@{}l}{\tablegroup{Qwen3.5-9B}} \\
Direct & 0.505 & 0.471 \\
AuditMap + SFT & 0.651 & 0.675 \\
\bottomrule
\end{tabular*}
\end{table}

\paragraph{Headline uncertainty.}
\Cref{tab:headline_uncertainty} adds paired uncertainty for all locally available frozen headline contrasts whose scores reproduce the main table exactly.
We resample scenes jointly across the two methods 4,000 times with seed 0, recomputing the task-macro score in each sample.
The contrasts use 274 scenes for 27B and Gemma and 273 for the matched 9B subset.
These intervals quantify variation across evaluation scenes for fixed predictions; they do not estimate variability across new decoding runs.

\begin{table}[t]
\centering
\caption{Frozen local-model headline comparisons on VSI-Bench-Debiased. Scores and gains are percentages; grey subscripts give paired 95\% scene-bootstrap intervals. The 9B comparison uses 2,332 matched questions; the others use all 2,362.}
\label{tab:headline_uncertainty}
\tableformat
\begin{tabular*}{\linewidth}{@{\extracolsep{\fill}}lrrr@{}}
\toprule
\tablehead{Backbone} & \tablehead{Direct} & \tablehead{System} & \tablehead{Gain} \\
\midrule
Qwen3.8-27B & 53.7 & 68.1 & \scoreci{+14.4}{+11.9}{+16.8} \\
Gemma-4-31B & 48.9 & 58.4 & \scoreci{+9.5}{+6.9}{+12.1} \\
Qwen3.5-9B & 48.1 & 62.7 & \scoreci{+14.6}{+12.1}{+17.1} \\
\bottomrule
\end{tabular*}
\vspace{2pt}
\end{table}

\subsection{Supervised Trace Training}
\label{sec:sft_details}
\paragraph{Data construction.}
Qwen3.8-27B with AuditMap collects traces from internal VSI-590K-derived question pools~\cite{cambrians} over ScanNet~\cite{scannet}, ScanNet++~\cite{scannetpp}, and ARKitScenes~\cite{arkitscenes}. Dataset-specific annotation filters and choice-format conversion construct the pool; VSI-Bench itself supplies no official training split. The frozen teacher manifest contains 2,349 questions from 1,434 scenes, with zero question or scene overlap with the 1,000-question validation pool, full VSI-Bench, or ReVSI-Tiny.
We retain correct choices and numerical answers with MRA at least 0.5, excluding infrastructure, format, and budget failures.
The retained pool contains 1,684 training episodes and 54 held-out episodes.
Each example pairs the actual teacher request after map summarization and image eviction with its complete response, including reasoning and tool arguments.
We use the student's template and image processor, retain available image inputs, and discard examples exceeding 49,152 total or 12,288 response tokens without truncation.
The resulting training set contains 31,329 agent calls. The 54 held-out teacher episodes support loss checks; online checkpoint selection uses 500 questions from the separate validation pool. Auditor localization requests are excluded from the supervised targets, although the trained checkpoint also serves as the auditor during inference.

\begin{figure}[t]
    \centering
    \includegraphics[width=\columnwidth]{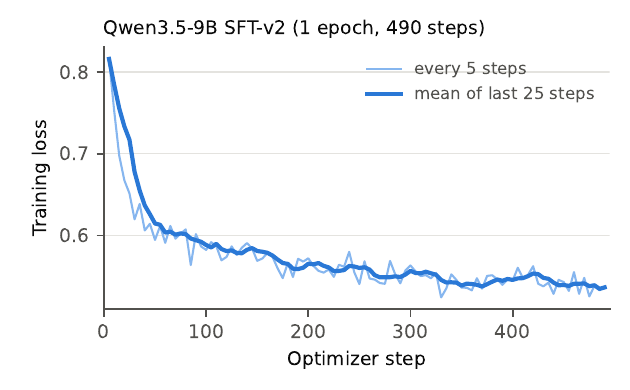}
    \caption{Loss curve of Qwen3.5-9B SFT.}
    \label{fig:sft_loss}
\end{figure}

\paragraph{Objective and optimization.}
For teacher request $x_i$ and response $y_i$, we minimize
\begin{equation}
\mathcal L_{\mathrm{SFT}}=-\frac1N\sum_{i=1}^{N}
\frac{\sum_t w_{it}\log p_\theta(y_{it}\mid x_i,y_{i,<t})}{\sum_t w_{it}},
\end{equation}
where $w_{it}=3$ within tool-call spans and $1$ elsewhere; input tokens receive no loss.
Starting from Qwen3.5-9B, we freeze the visual encoder and train one epoch with learning rate $10^{-5}$, 3\% warmup, a cosine schedule, and an effective batch of 64 calls.
Training uses bfloat16, ZeRO-2~\cite{zero}, and SDPA on eight H200 GPUs; 490 updates take about 7.3 hours.
Checkpoint selection uses 500 disjoint validation questions with identical AuditMap settings; the raw question-averaged score rises from 0.4834 to 0.7104.
The student serves both the agent and the auditor's separate VLM calls.
\cref{fig:sft_loss} shows the loss curve.

\paragraph{Direct-trace control.}
We also fine-tuned Qwen3.5-9B on successful Direct traces generated from 64 uniformly sampled frames.
This control uses the same amount of training data as AuditMap trace SFT; \cref{tab:sft_trace_source} compares the two variants.

\paragraph{Matched evaluation.}
The pretrained Direct and supervised AuditMap comparison excludes the union of missing and infrastructure-failed questions, yielding 5,083 VSI and 2,332 VSI-Bench-Debiased pairs.
Both ReVSI arms contain all 1,093 questions.
Their shared parser extracts the explicit final answer or, when absent, a terminal choice letter or numerical answer; it never searches reasoning for a favorable answer.
The pretrained 9B AuditMap row in the main table uses all 2,362 VSI-Bench-Debiased questions and is reported separately from this matched comparison.

\begin{table}[t]
\centering
\caption{Qwen3.5-9B trained on equal amounts of successful Direct or AuditMap traces. Scores (\%) use task-macro averaging on VSI-Bench-Debiased and question averaging on MindCube-Tiny. The AuditMap row uses 2,332 and 1,050 questions, respectively.}
\label{tab:sft_trace_source}
\tableformat
\setlength{\tabcolsep}{3pt}
\begin{tabular*}{\linewidth}{@{\extracolsep{\fill}}lrr@{}}
\toprule
\tablehead{Variant} & \tablehead{\shortstack{VSI-Bench-\\Debiased}} & \tablehead{MindCube-Tiny} \\
\midrule
Direct (64 frames) + SFT & 55.2 &49.8 \\
AuditMap + SFT & 62.7 & 66.3 \\
\bottomrule
\end{tabular*}
\end{table}

\subsection{Inference Cost}
\label{sec:efficiency_details}
\begin{figure}[t]
    \centering
    \includegraphics[width=\columnwidth]{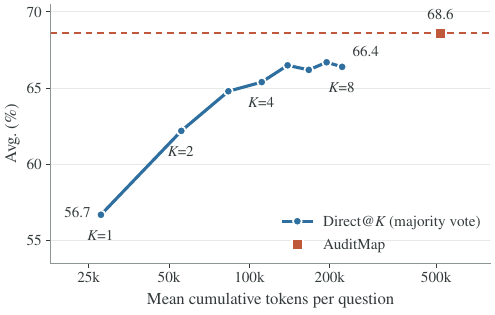}
    \caption{Direct@$K$ on the 989-question ablation subset with Qwen3.8-27B. Direct@$K$ samples the 64-frame Direct baseline $K$ times and takes a majority vote for multiple-choice questions or the median for numerical answers; its cost is $K$ times the mean Direct request (27.8k tokens). AuditMap reaches 68.6\% at a mean of 519k cumulative agent tokens on the same questions.}
    \label{fig:direct_k}
\end{figure}

\Cref{tab:efficiency} separates cumulative agent tokens from the final request length.
Both include input and output; cumulative usage includes repeated context and discarded continuations, while the auditor's separate VLM calls are excluded.
VSI summaries use 5,130 records per 27B arm, 5,084 Direct and 5,129 supervised 9B records; all ReVSI arms use 1,093 records.
Usage summaries include every available record, whereas paired accuracy uses the matched sets defined above.
Image eviction runs every two rounds and removes four earlier images; the map summary is limited to 16,000 characters.
Each audited rollout is capped at 240 tool calls, three hours, and 16 million cumulative tokens.
Although tool use increases cumulative token cost, the final AuditMap request is shorter than the Direct request. \Cref{fig:direct_k} compares AuditMap with Direct@$K$, which spends additional tokens on repeated Direct samples: accuracy rises from 56.7\% at $K{=}1$ and levels off at 66--67\% for $K\ge5$ (139k--222k tokens), below the 68.6\% of AuditMap in \cref{tab:core_ablation}.

\begin{table}[t]
    \centering
    \caption{Mean agent usage per episode. Tokens are in thousands; Total sums all calls, and Final counts the last request and response. 27B is Qwen3.8-27B; 9B is Qwen3.5-9B.}
    \label{tab:efficiency}
    \tableformat
    \begin{tabular*}{\linewidth}{@{\extracolsep{\fill}}lrrr@{}}
        \toprule
\tablehead{Protocol} & \tablehead{Calls} & \tablehead{Total (k)} & \tablehead{Final (k)} \\
        \midrule
        \multicolumn{4}{l}{\tablegroup{VSI-Bench}}\\
        27B: Direct & 1.0 & 27.3 & 27.3\\
        27B: AuditMap & 27.8 & 758 & 24.2\\
        9B: Direct & 1.0 & 35.3 & 35.3\\
        9B: AuditMap + SFT & 29.2 & 740 & 23.4\\
        \addlinespace[2pt]
        \multicolumn{4}{l}{\tablegroup{ReVSI-Tiny}}\\
        27B: Direct & 1.0 & 28.1 & 28.1\\
        27B: AuditMap & 30.3 & 833 & 25.2\\
        9B: Direct & 1.0 & 36.7 & 36.7\\
        9B: AuditMap + SFT & 34.8 & 934 & 25.2\\
        \bottomrule
    \end{tabular*}
\end{table}

\subsection{Persistent-map Reuse and Cross-task Evaluation}
\label{sec:transfer_details}
\paragraph{Scene-map reuse.}
We use two disjoint sets of 64 VSI-style training scenes, with six questions per scene and no overlap with validation or test.
The independent condition initializes a fresh map; the reuse condition inherits general observations and accepted object records from the preceding question.
Previous questions, answers, question-specific audit records, and revision history are excluded.
Question order is randomized, and both conditions retain the same per-rollout tools, audit settings, and budgets.
Inherited maps reduce measurement clicks by 20--21\% across the six questions.

\paragraph{2D feasibility evaluations.}
Video-MME selects one non-spatial question per long video with seed 0: 300 videos, without subtitles.
ChartQA selects 150 human and 150 augmented test questions with seed 0, covering 280 chart images.
AuditMap uses named 2D clicks and a persistent map of 2D observations, without reconstruction.
Both methods use the same Qwen3.8 service and answer instructions; ChartQA's number-only formatting instruction was adapted during a partial pilot on the same subset. Video-MME uses exact choice accuracy, and ChartQA uses relaxed accuracy with 5\% numerical tolerance. \Cref{tab:generality_pairs} gives paired differences with 4,000 question-bootstrap samples and seed 0. AuditMap also gives moderate yet consistent gains on these non-spatial tasks.

\begin{table}[t]
    \centering
    \caption{Paired 2D evaluations on 300 questions per benchmark. Entries give correct-answer counts; grey subscripts give 95\% intervals for the accuracy difference.}
    \label{tab:generality_pairs}
    \tableformat
    \begin{tabular*}{\linewidth}{@{\extracolsep{\fill}}lrrl@{}}
        \toprule
\tablehead{Benchmark} & \tablehead{Direct} & \tablehead{AuditMap} & \tablehead{$\Delta$} \\
        \midrule
        Video-MME & 197 & 216 & \scoreci{+0.06}{+0.03}{+0.10}\\
        ChartQA & 251 & 275 & \scoreci{+0.08}{+0.04}{+0.11}\\
        \bottomrule
    \end{tabular*}
\end{table}

\subsection{Ablations}
\label{sec:component_controls}
The ablations use frozen Qwen3.8-27B and a task-stratified sample of 989 VSI-Bench-Debiased questions drawn with seed 0: 125 for each task except route planning, which uses all 114, with relative direction split 42/42/41 across difficulty levels.
Each variant other than the Tool Agent baseline differs from AuditMap only in the components it removes; the actor, tools, overview, map format, and request limits are otherwise unchanged.
\Cref{tab:core_ablation} in the main paper compares all 989 questions. \Cref{tab:core_ablation_gemma} repeats the ablation for Gemma-4-31B on the 986 questions with outcomes in all of its conditions.
\begin{table}[t]
\centering
\caption{Overall paired protocol comparison on 986 VSI-Bench-Debiased questions with Gemma-4-31B. Avg. averages all eight tasks. The first three rows successively remove trace correction and re-observation.}
\label{tab:core_ablation_gemma}
\tableformat
\setlength{\tabcolsep}{3pt}
\begin{tabular*}{\linewidth}{@{\extracolsep{\fill}}lrl@{}}
\toprule
\tablehead{Protocol} & \tablehead{Avg. (\%)} & \tablehead{Difference} \\
\midrule
AuditMap & \scoreci{58.7}{-0.7}{+1.1} & --- \\
w/o trace correction & \scoreci{54.1}{-1.5}{+1.7} & -4.6\\
w/o re-observation & \scoreci{52.6}{-3.1}{+2.1} & -1.5\\
\addlinespace[2pt]
\hline
AuditMap w/o map & \scoreci{53.2}{-2.8}{+1.8} & --- \\
\bottomrule
\end{tabular*}
\end{table}

\paragraph{Auditing, re-observation, and trace correction.}
\Cref{tab:core_ablation} in the main paper removes components from full AuditMap in sequence.
Without trace correction, later accepted measurements are added to the ongoing conversation without replacing earlier failed responses or regenerating reasoning.
Without re-observation, trace correction is also disabled, and the auditor still checks requested measurements but no longer searches for a better view after a failed check, leaving the evidence blank.
Without auditing, the protocol reduces to the Tool Agent.
The main paper reports averages of 68.6\% for full AuditMap, 66.4\% without trace correction, 62.1\% without re-observation, and 59.4\% for the Tool Agent: trace correction contributes 2.2 percentage points, re-observation a further 4.3, and auditing itself 2.7.
Keeping auditing, re-observation, and trace correction but removing stored object records, memory retrieval, and map summaries gives 62.3\%, 6.3 points below full AuditMap.

For Gemma-4-31B (\cref{tab:core_ablation_gemma}), the variants follow the same definitions.
Removing trace correction lowers the average score by 4.6 percentage points, and additionally removing re-observation costs a further 1.5.
Removing the persistent map from full AuditMap lowers the score by 5.5 points.
All averages use the eight-task macro score with relative-direction difficulties averaged first.

\paragraph{Absolute-distance check.}
Disabling only the absolute-distance check tests the contribution of task-specific distance feedback.
\Cref{tab:distance_check} toggles only this check in each model variant, retaining all other settings.
Each variant uses questions present in both of its arms; the summary recomputes the six gains on the common intersection before averaging, so it need not equal the mean of the rounded row differences. The estimator is defined in \cref{sec:audit_implementation}.

\begin{table}[!htb]
\centering
\caption{Absolute-distance check on VSI-Bench-Debiased. MRA (\%) with all other settings fixed; grey subscripts give paired 95\% intervals for the gain.}
\label{tab:distance_check}
\tableformat
\begin{tabular*}{\linewidth}{@{\extracolsep{\fill}}lrrr@{}}
\toprule
\tablehead{Backbone} & \tablehead{Without} & \tablehead{AuditMap} & \tablehead{Gain} \\
\midrule
Qwen3.8-27B & 59.6 & 60.6 & \scoreci{+0.9}{-2.7}{+4.7} \\
Gemma-4-31B & 41.0 & 52.6 & \scoreci{+11.5}{+7.7}{+15.3} \\
Qwen3.5-9B & 34.4 & 47.4 & \scoreci{+13.0}{+8.5}{+17.3} \\
\quad + SFT & 51.1 & 57.9 & \scoreci{+6.8}{+2.8}{+11.0} \\
GPT-5.6-luna & 45.2 & 51.2 & \scoreci{+6.0}{+2.0}{+9.9} \\
Claude Opus 5 & 61.7 & 60.0 & \scoreci{-1.7}{-4.8}{+1.3} \\
\midrule
\multicolumn{3}{@{}l}{Mean over six variants} & \scoreci{+6.2}{+4.0}{+8.3} \\
\bottomrule
\end{tabular*}
\end{table}

\end{document}